\PassOptionsToPackage{hyperfootnotes=false}{hyperref}
\documentclass[a4paper,fleqn]{cas-sc}
\usepackage[numbers,sort&compress]{natbib}
\usepackage[caption=false]{subfig}
\usepackage{tikz}
\usetikzlibrary{arrows.meta}
\usepackage{placeins}%

\hypersetup{pdftitle={BiSF-Net: A bidirectional skip fusion network with multi-kernel attention decoding for IoMT-integrated thyroid nodule segmentation}}
\newcommand{\rev}[1]{#1}

\newcommand{\nameYOLO}{YOLO-Seg}
\newcommand{\nameMamba}{Mamba-UNet}
\newcommand{\nameTransAtt}{TransAttUNet}
\newcommand{\nameSwin}{Swin-Unet}
\newcommand{\sd}[1]{\,{\scriptsize$\pm$#1}}

\newif\ifblind
\ifnum\value{blind}>0\relax\blindtrue\else\blindfalse\fi
\makeatletter
\g@addto@macro\UrlBreaks{\do\-}
\makeatother

\begin{document}
\let\WriteBookmarks\relax
\shorttitle{\rev{BiSF-Net for IoMT-integrated thyroid nodule segmentation}}
\shortauthors{M. Kanwal et al.}

\title[mode=title]{\texorpdfstring{\rev{BiSF-Net: A bidirectional skip fusion network with multi-kernel attention decoding for IoMT-integrated thyroid nodule segmentation}}{BiSF-Net: A bidirectional skip fusion network with multi-kernel attention decoding for IoMT-integrated thyroid nodule segmentation}}

\author[1]{Mehreen Kanwal}
\author[1]{Seungun Park}
\author[1]{Yunsik Son}
\cormark[1]
\ead{sonbug@dongguk.edu}

\affiliation[1]{organization={Department of Computer Science and Artificial Intelligence, Dongguk University},
  addressline={30, Pildong-ro 1-gil, Jung-gu},
  city={Seoul},
  postcode={04620},
  country={Republic of Korea}}
\cortext[1]{Corresponding author}

\begin{abstract}
A teleultrasound service that receives thyroid scans from several clinics
must delineate nodules in images acquired under different conditions.
We investigate how a change in image source affects segmentation and
whether a small set of local annotations can improve transfer. We propose
BiSF-Net for the image analysis stage of an Internet of Medical Things
workflow in which a remote service returns a nodule mask for clinical
review. Two rounds of bidirectional feature exchange combine fine
boundary detail with information about surrounding tissue. \rev{At each
decoder stage, an attention-guided block fuses the responses of three
kernel sizes with a learned Choquet integral, and a second learned Choquet
integral combines the auxiliary training losses. We evaluated BiSF-Net
offline} against \rev{13} alternatives
on two public thyroid ultrasound datasets. With 4.98 million trainable
parameters, BiSF-Net achieved the highest mean Dice score in both
comparisons, reaching 0.8659 on the TN3K test set and 0.8368 in
five-fold cross-validation on DDTI. The corresponding intersection over
union scores were 0.7847 and 0.7423. In a separate transfer experiment,
the TN3K-trained model achieved a Dice score of 0.6595 on DDTI.
Adaptation using labels from 20\% of the DDTI development set raised
Dice to 0.7978\rev{, and the median average symmetric surface distance
fell from 8.42 to 3.76 pixels} on the $224\times224$ evaluation grid. The improvement in both overlap and boundary accuracy supports
evaluating a shared model on local scans and assessing the benefit of
adaptation before introducing it at a new site.
\end{abstract}


\ExplSyntaxOn
\seq_if_empty:NT \g_stm_orcid_seq { \let\printorcid\relax }
\box_set_wd:Nn \g_stm_key_box {0pt}
\ExplSyntaxOff
\maketitle

\section{Introduction}\label{sec:introduction}
In asynchronous teleultrasound, acquisition and interpretation can take
place at different sites and at different times. In a thyroid imaging
study in Peru, local operators recorded ultrasound sweeps and transmitted
the clips for later review by a remote specialist~\cite{marini2021thyroid}.
Other researchers have examined how data science, mobile health
technologies and large language models can support remote disease
management and clinical decision-making~\cite{latif2020leveraging,latif2018mobile,phongpreecha2026large}.
A segmentation service could process selected frames between acquisition
and review. When the clinician opens a frame, the proposed contour would
already be available for inspection and correction.

\begin{figure}[pos=!t]
\centering
\includegraphics[width=0.89\linewidth]{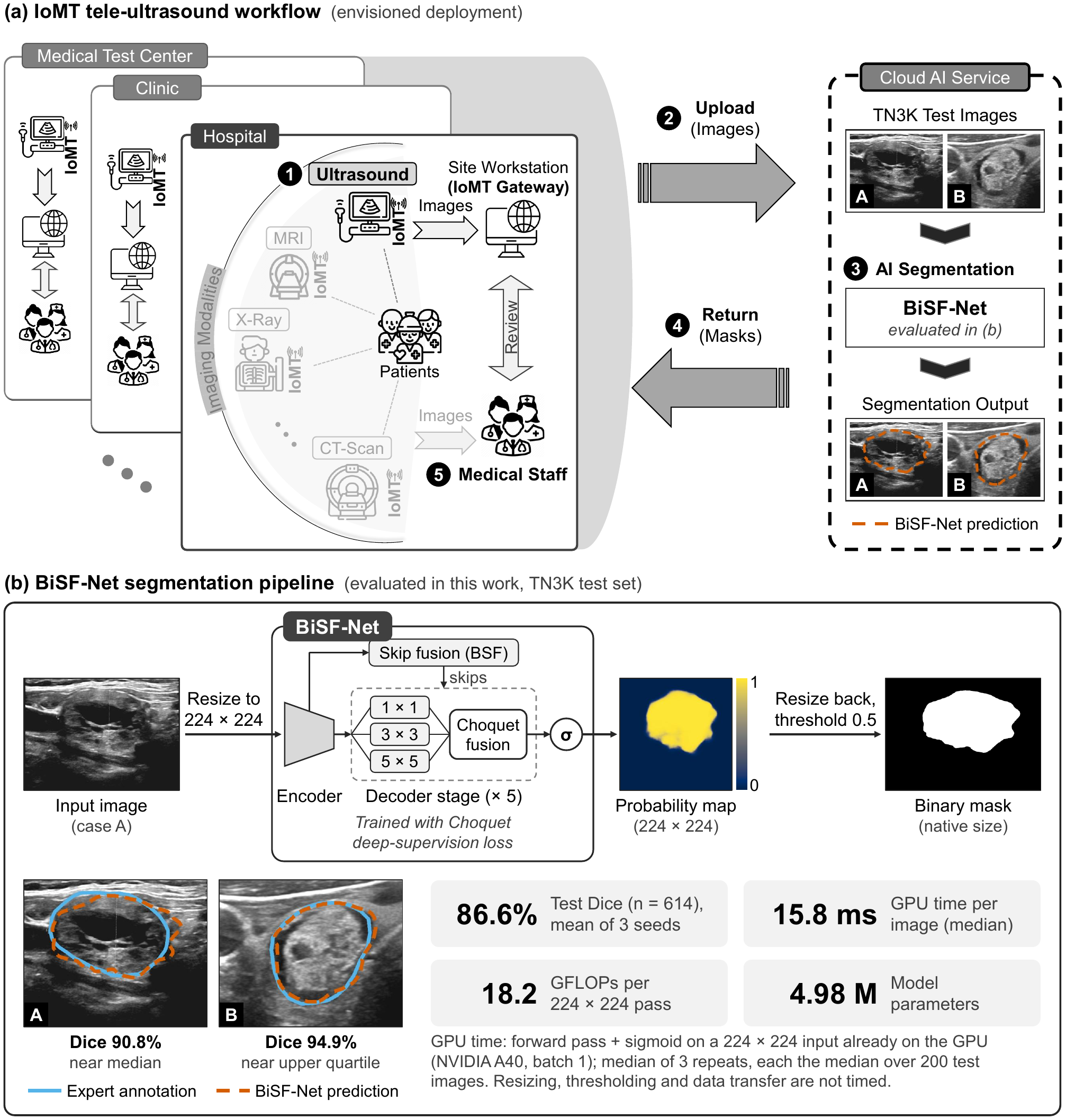}
\caption{\small \textbf{(a)} Envisioned IoMT teleultrasound workflow. An
ultrasound scanner at a hospital, clinic or medical test center acquires a
thyroid image (1), the site workstation uploads it to a cloud AI service
(2) and BiSF-Net segments the nodule (3). The service returns a mask (4)
for review by medical staff (5). Network transfer, cloud hosting, data
security and clinical use were not evaluated, and the greyed-out
modalities are outside the scope of this work.
\textbf{(b)} Offline evaluation of \rev{BiSF-Net} with Choquet fusion
and deep supervision. TN3K~\cite{gong2021tn3k} cases A (0323) and B (0227)
illustrate predictions near the median and upper quartile of per-image
Dice in the seed-42 run. Solid blue contours show expert annotations and
dashed vermilion contours show predictions. The 86.6\% Dice score
\rev{is the mean over all 614 test images and seeds 42, 43 and 44, as
reported in Table~\ref{tab:sota}}.
GPU time is the median time of one forward pass including the sigmoid on a
$224\times224$ input (NVIDIA A40, batch 1); resizing, thresholding and
data transfer are not timed. GFLOPs count one $224\times224$ forward pass
with 1 multiply--accumulate $=2$ FLOPs. Panel (a)
adapts Figure~1 of Rehman et al.~\cite{rehman2026} under
\href{https://creativecommons.org/licenses/by/4.0/}{CC BY 4.0}.}
\label{fig:iomt}
\end{figure}

In an Internet of Medical Things (IoMT) system, the scanner and site
workstation can connect to a remote computing service.
Rehman et al.~\cite{rehman2026} described such a workflow for
brain age estimation from magnetic resonance images. Other researchers
have fused multimodal neuroimages for brain age estimation in
metaverse-based healthcare~\cite{usman2026} and analyzed acoustic
signals for abnormal heartbeat detection from phonocardiograms with deep
learning~\cite{latif2018phonocardiographic} and for cross-lingual speech
emotion recognition~\cite{latif2018cross}. For thyroid
ultrasound, the output of interest is a mask that must align with the
source image. In the workflow proposed in Figure~\ref{fig:iomt}(a), the
workstation sends a B-mode frame to a shared service. BiSF-Net estimates
a foreground probability at each pixel. The service restores the map to
the original image dimensions, applies a fixed threshold and returns a
mask for the clinician to review as an overlay.

A shared model may receive images from scanners and operators that were
absent from its training data. Xu et al.~\cite{xu2023thyroidgeneralization}
studied thyroid ultrasound images from 208 hospitals acquired on equipment
from 12 vendors. Among the segmentation models they compared, the model
trained on the nationwide dataset achieved the highest Dice score.
Other researchers have addressed variation in image quality and
acquisition through image enhancement for brain MRI
classification~\cite{ullah2020hybrid}, retrospective motion correction
in multishot MRI~\cite{usman2020retrospective,latif2018automating} and an
image source-agnostic pipeline for quantifying HER2 amplification in
pathology~\cite{usman2025her2}.
A clinic joining a shared service, however, may initially have few
annotated images. The relevant comparison is then between a model
transferred directly from another source and the same model adapted
with a limited number of local annotations.

\begin{figure}[pos=!htbp]
\centering
\setlength{\tabcolsep}{1.5pt}
\newcommand{\cw}{0.19\linewidth}
\definecolor{nodulearrow}{RGB}{0,210,0}
\newcommand{\nar}[4]{%
  \draw[-{Stealth[length=4.2pt,width=4.2pt]},draw=nodulearrow,
        line width=1.05pt,line cap=round] (#1,#2) -- (#3,#4);}
\newcommand{\arrowpanel}[2]{%
  \begin{tikzpicture}[baseline=(image.south)]
    \node[anchor=south west,inner sep=0] (image) at (0,0)
      {\includegraphics[width=\cw]{#1}};
    \begin{scope}[x={(image.south east)},y={(image.north west)}]
      #2
    \end{scope}
  \end{tikzpicture}}
\begin{tabular}{@{}ccccc@{}}
\arrowpanel{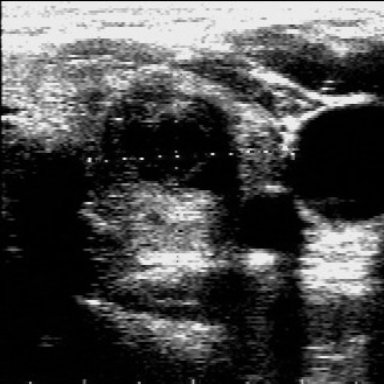}{%
  \nar{0.38}{0.95}{0.40}{0.82}
  \nar{0.16}{0.88}{0.28}{0.79}
  \nar{0.12}{0.60}{0.23}{0.60}
  \nar{0.77}{0.61}{0.64}{0.58}
  \nar{0.72}{0.24}{0.59}{0.35}
  \nar{0.44}{0.20}{0.44}{0.30}} &
\arrowpanel{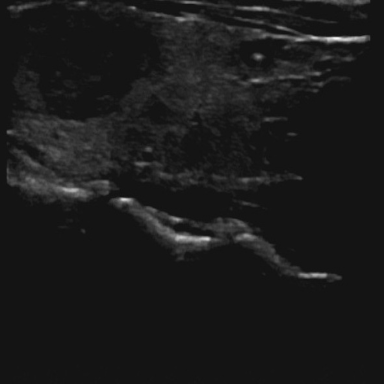}{%
  \nar{0.55}{0.98}{0.41}{0.92}
  \nar{0.58}{0.82}{0.43}{0.82}
  \nar{0.49}{0.61}{0.39}{0.71}
  \nar{0.07}{0.52}{0.11}{0.70}
  \nar{0.18}{0.49}{0.19}{0.69}
  \nar{0.28}{0.55}{0.28}{0.68}} &
\arrowpanel{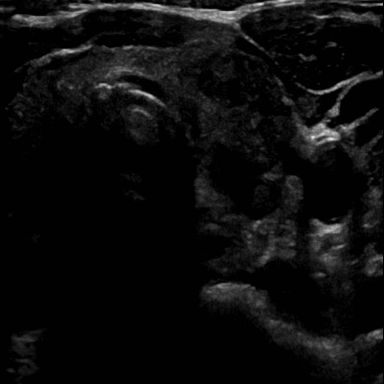}{%
  \nar{0.43}{0.80}{0.51}{0.80}
  \nar{0.78}{0.80}{0.69}{0.80}
  \nar{0.60}{0.97}{0.60}{0.87}
  \nar{0.45}{0.54}{0.54}{0.54}
  \nar{0.81}{0.54}{0.72}{0.54}
  \nar{0.65}{0.35}{0.65}{0.43}} &
\arrowpanel{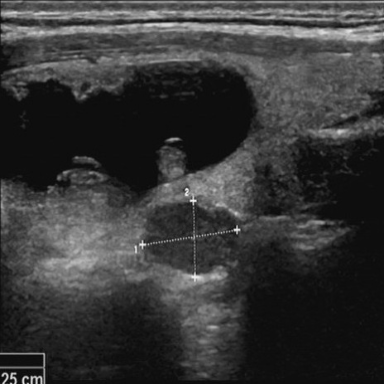}{%
  \nar{0.10}{0.99}{0.14}{0.87}
  \nar{0.39}{0.96}{0.39}{0.86}
  \nar{0.72}{0.96}{0.60}{0.86}
  \nar{0.80}{0.74}{0.68}{0.74}
  \nar{0.18}{0.39}{0.24}{0.49}
  \nar{0.69}{0.48}{0.56}{0.51}
  \nar{0.27}{0.35}{0.37}{0.35}
  \nar{0.70}{0.35}{0.58}{0.35}
  \nar{0.48}{0.17}{0.48}{0.27}} &
\arrowpanel{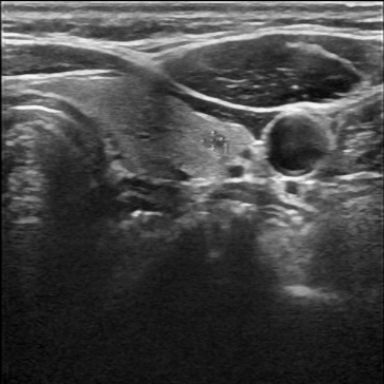}{%
  \nar{0.38}{0.64}{0.51}{0.64}
  \nar{0.72}{0.64}{0.60}{0.64}
  \nar{0.55}{0.82}{0.55}{0.67}
  \nar{0.55}{0.45}{0.55}{0.60}} \\
\includegraphics[width=\cw]{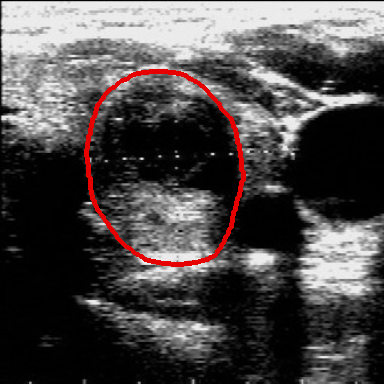} &
\includegraphics[width=\cw]{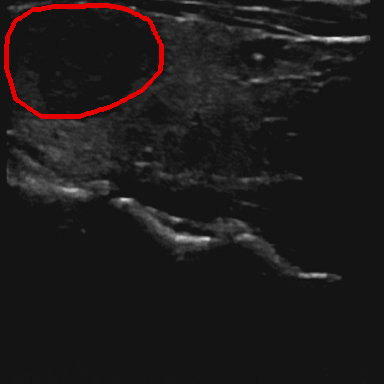} &
\includegraphics[width=\cw]{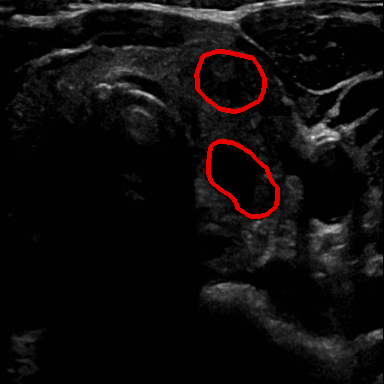} &
\includegraphics[width=\cw]{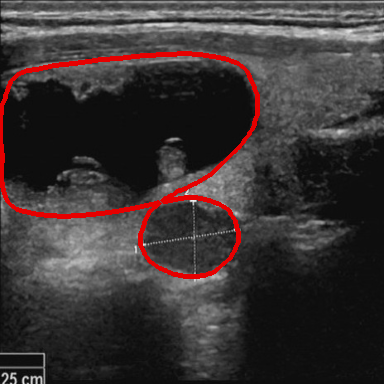} &
\includegraphics[width=\cw]{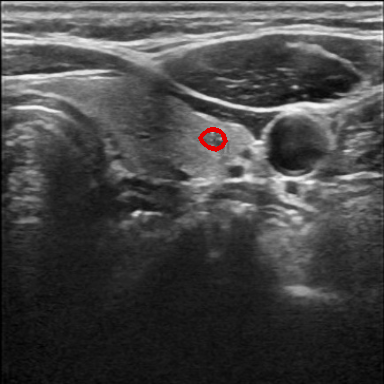} \\
\small (a) Texture&\small (b) Faint edge&\small (c) Faint edge&\small (d) Shape&\small (e) Size
\end{tabular}
\caption{\small TN3K test images~\cite{gong2021tn3k}. Green arrows mark the nodules (top)
and red contours show the expert annotations (bottom).
The examples show heterogeneous texture, two poorly defined margins, an
irregular outline and a small nodule.}
\label{fig:nods}
\end{figure}

A contour provides the basis for describing nodule size and
shape~\cite{uludag2023management}. The examples in
Figure~\ref{fig:nods} illustrate why a single imaging scale can be
misleading. Along a faint margin, the tissue on either side can have
similar intensity. A wider field of view helps establish which region
belongs to the nodule. For a small lesion, however, downsampling can
remove much of the evidence needed to place the boundary. A displacement
of a few pixels can then affect a large fraction of the predicted area.
Other researchers have studied small or poorly delineated targets in
other modalities, including lung nodules in computed
tomography~\cite{usman2020volumetric,usman2023deha,usman2025multi} and
brain tumors in magnetic resonance images~\cite{ullah2022cascade,rehman2023selective}.

U-Net passes high-resolution encoder features directly to the
decoder~\cite{ronneberger2015unet}. Subsequent designs exchange information
between neighboring skip levels~\cite{li2024fusionunet} or combine
multiple receptive fields during decoding~\cite{rahman2024emcad}.
Other researchers have applied attention-based and transformer-based
segmentation networks to mandibular canals in cone-beam computed
tomography~\cite{usman2022dual}, teeth in panoramic
radiographs~\cite{kanwal2023mask} and ischemic stroke lesions in
diffusion MRI~\cite{usman2025stroke}.
For a shared segmentation service, the design problem is to retain both
fine and coarse evidence while limiting the computation required for
each incoming frame.

BiSF-Net refines the skip features before decoding. Each of two rounds
first propagates fine detail to coarser levels and then carries the
updated context back to the finer levels.
At each decoder stage, channel and spatial attention guide three
depthwise convolution branches\rev{, whose outputs are fused by a
channel-wise Choquet integral}. Five auxiliary heads supervise
intermediate features during training\rev{, and a second Choquet integral
combines their losses}. At inference, only the primary
head produces the mask. \rev{The capacities of both integrals are learned
jointly with the network, and all results reported in this paper,
including Figure~\ref{fig:iomt}(b), are from this model.}

We evaluate BiSF-Net under three conditions relevant to a shared service. First, we compare it with
\rev{13} alternatives on TN3K and DDTI~\cite{gong2021tn3k,pedraza2015ddti}
under a common protocol. We relate segmentation accuracy to parameter
count and computation per frame, and examine boundary agreement and
probability calibration on TN3K. Second, we test sensitivity to image
quality by applying speckle, blur and contrast reduction separately to
the same test images while holding the model weights fixed. Third, we
transfer a TN3K-trained model to DDTI. Evaluating it on the same held-out
images before and after adaptation quantifies the change in accuracy
when a limited set of target annotations becomes available.

The two datasets differ in several respects, so we cannot attribute a
transfer gap to a particular scanner, operator or acquisition protocol.
The experiments evaluate image analysis offline. Network latency, cloud
capacity and the effect of the returned masks on clinical decisions
require separate evaluation\rev{, as does the security of the images and
masks exchanged between sites. In IoT networks, this involves intrusion
detection, which can be trained on privacy-preserving synthetic
data~\cite{alabdulwahab2024ctgan}, and the assessment of side-channel
leakage from connected devices~\cite{alabdulwahab2025sca}}.
Other researchers have studied the reliability of the power electronic
systems on which connected equipment depends, including fuel cell
electric vehicles~\cite{rehman2024critical}, standalone
inverters~\cite{basit2021robust,nguyen2021improved} and AC/DC and DC/DC
converters~\cite{rehman2024improved,rehman2023state}.

\section{Related work}
\subsection{Thyroid and ultrasound segmentation}
Early learning-based thyroid segmentation largely followed the U-Net
encoder--decoder formulation~\cite{ronneberger2015unet}. Subsequent studies
introduced task-specific context. The TN3K~\cite{gong2021tn3k} work jointly
learned thyroid-region and nodule masks, while TRFE+ used a thyroid-region prior to
reduce responses outside the gland~\cite{gong2023trfe}. SGUNet incorporated
semantic guidance into decoder reconstruction~\cite{pan2021sgunet}, and
suggestion--enhancement networks refined an initial localization through a
second stage~\cite{nguyen2022suggestion}.

Recent thyroid-specific models increasingly combine multi-scale processing,
attention, and auxiliary learning. MAXed-Net uses multi-scale self-guided
attention and dynamically selected self-distillation targets~\cite{usman2024intelligent}.
DAC-Net combines depthwise convolution, attention, and cross-scale connections
in a compact U-shaped architecture~\cite{yang2024dacnet}. GDSSA-Net
progresses from contour-oriented supervision to complete-mask supervision and
combines intermediate outputs through self-ensembling~\cite{farooq2025gdssa}.
Other researchers have also segmented thyroid nodules with anatomy-guided
transformer representations~\cite{farooq2025anatomy}, semi-supervised
multitask transformers~\cite{farooq2026ssmt} and deblurring masked image
modeling~\cite{farooq2025mim}.

Related ultrasound methods also vary the receptive field. ESKNet combines
selective kernels, channel and spatial recalibration, and deep
supervision~\cite{chen2024esknet}. MF-Net exchanges spatial and frequency
information between convolutional and Transformer features~\cite{wang2024mfnet}.
Other researchers have segmented breast masses in ultrasonography with a
residual attention-based, uncertainty-guided mean teacher trained on
partially labeled data~\cite{farooq2023residual}.
These approaches motivate a question about the fusion rule itself. If two
branches respond to the same edge, simple addition can count that evidence
twice. A learned set function can represent a smaller joint contribution.

\subsection{Global context and decoding}
Hybrid and pure-transformer approaches seek broader spatial interaction than
standard convolution. TransUNet combines convolutional features with a Vision
Transformer~\cite{chen2021transunet}, Swin-Unet uses shifted-window attention
in a U-shaped hierarchy~\cite{cao2022swinunet}, and TransAttUnet introduces
multi-level attention guidance~\cite{chen2023transattunet}. State-space models
such as Mamba-UNet provide an alternative form of long-range mixing with
approximately linear sequence complexity~\cite{wang2024mambaunet}. Other
researchers have used a complex Swin Transformer to accelerate
enhanced susceptibility map-weighted imaging reconstruction~\cite{usman2025complex}.
These architectures broaden contextual modeling, but parameter count, pre-training,
and limited annotated ultrasound data complicate attribution of their gains.
Other researchers have evaluated pre-trained foundation models for
retinal-image-based carotid atherosclerosis prediction~\cite{lee2025optimizing}
and for opportunistic screening from chest radiographs~\cite{rehman2026chest},
fused foundation-model features for reliable dense prediction in medical
image segmentation~\cite{khan2026legdino}, and stratified cardiovascular
disease risk from abdominal computed tomography~\cite{rehman2025opportunistic}.

\subsection{Cross-scale refinement and efficient decoding}
Skip connections return fine encoder features to the decoder, but a direct
transfer can combine representations with different semantic content. Nested
skip pathways in U-Net++ progressively reduce this gap~\cite{zhou2018unetpp},
whereas FusionU-Net explicitly exchanges information between adjacent skip
levels~\cite{li2024fusionunet}. Its fusion module performs a chained
fine-to-coarse sweep followed by a coarse-to-fine sweep, uses
space-to-depth/depth-to-space rearrangement for scale alignment, and stacks two
independently parameterized fusion rounds. Other researchers have fused
features from multiple encoders, for example with bidirectional maximum
intensity projections for lung nodule detection~\cite{usman2024meds}.
\rev{In BiSF-Net,} the native
and transferred features receive fixed mixing
coefficients. The \rev{Choquet integrals} are confined to the decoder branches
and the auxiliary objective.

Another approach retains efficient convolutional operations in the
decoder. EMCAD combines multi-scale depthwise convolution with attention on a
pyramid encoder~\cite{rahman2024emcad}. MK-UNet goes further toward an
ultra-lightweight design through multi-kernel depthwise inverted-residual
operators and channel, spatial, and grouped attention~\cite{mkunet}.
Other researchers have designed lightweight segmentation networks for IoT
and edge devices~\cite{iqbal2024ldmres} and an efficient hybrid
convolutional network with gradient histogram features for medical image
classification~\cite{alwajih2026phog}.
Channel and spatial gates select features within each stage~\cite{woo2018cbam,wang2020eca}.
Attention mechanisms and explainable models have also been applied by
other researchers to chest radiographs for COVID-19
detection~\cite{ullah2023densely} and cardiomegaly
detection~\cite{lee2021evaluation}.
BiSF-Net combines the gates with an additive merge of refined skips and
upsampled decoder features. Computational efficiency is likewise a goal in
power electronics, where other researchers have developed optimal,
computationally efficient and robust control strategies for permanent
magnet synchronous motor drives~\cite{rehman2021optimal,rehman2022computationally,ryu2021comparative,ryu2026robust}.

\subsection{Deep supervision and non-additive aggregation}
Deep supervision supplies shorter task-specific gradient routes by attaching
auxiliary objectives to intermediate representations~\cite{lee2015deeplysupervised}.
\rev{In medical imaging, it has been used beyond segmentation, for
example in a multitask autoencoder that estimates biological brain age
from structural magnetic resonance images~\cite{kanwal2026deeply}.}
Other researchers have used deep autoencoders for facial expression
recognition~\cite{usman2017facial} and multitask or semi-supervised
learning for diabetic retinopathy segmentation~\cite{ullah2023ssmd},
COVID-19 detection in chest X-rays~\cite{ullah2023mtss} and
Kellgren--Lawrence grading of knee radiographs~\cite{farooq2023dc}.
Data-driven supervision has also shown that useful head locations and targets
can depend on the segmentation problem~\cite{mishra2022datadriven}.
A fixed weighted sum assigns the same marginal coefficient to a head
regardless of the other losses. With a Choquet integral the coefficient
depends on which losses are larger. The corresponding M\"obius representation
expresses the same operation through minima over subsets~\cite{grabisch1997korder}.
We exploit the latter representation for dense feature maps and use the
ordered form for the five scalar losses.

\section{Proposed method}\label{sec:method}
\subsection{Framework overview}
\begin{figure}[pos=!htbp]
\centering
\includegraphics[width=\linewidth]{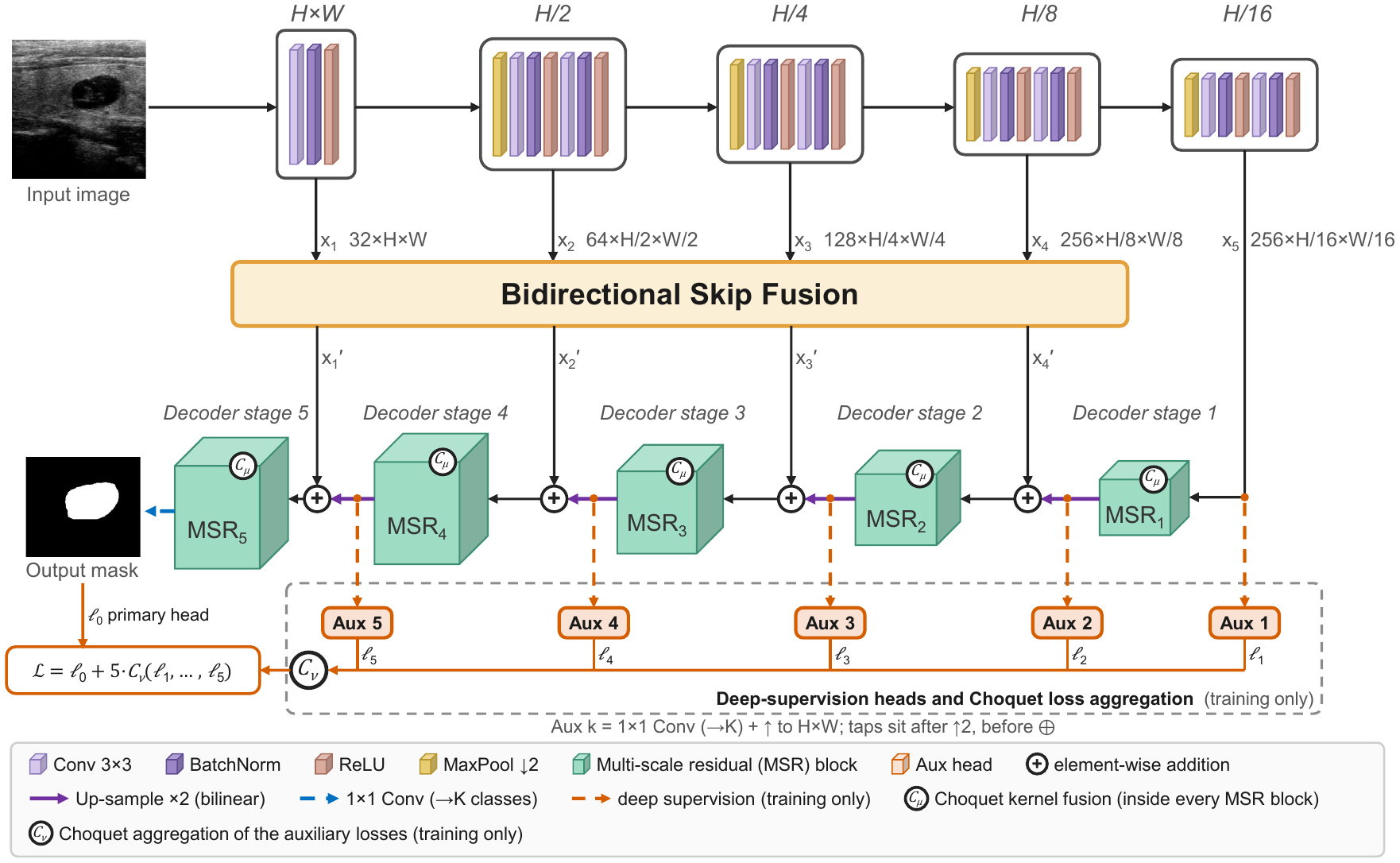}
\caption{\small \rev{Architecture of BiSF-Net.} The encoder runs from left to right and the
decoder from right to left. The labels $x_l$ and $x_l'$ denote the encoder
features $\mathbf{X}_l$ and the refined skips $\mathbf{S}_l$ of the text.
Orange dashed paths lead to five auxiliary heads used during training. The
primary head produces the output mask. Each MSR block fuses its kernel
branches with a Choquet integral (badge $C_{\mu}$,
Section~\ref{sec:choquet-fusion}), and the five auxiliary losses
$\ell_1,\ldots,\ell_5$ are aggregated by a second Choquet integral
(node $C_{\nu}$, Section~\ref{sec:choquet-loss}) and added to the primary
loss $\ell_0$.}
\label{fig:arch}
\end{figure}

\rev{BiSF-Net} is a fully convolutional network for delineating thyroid nodules in
B-mode ultrasound. As shown in Figure~\ref{fig:arch}, a five-level encoder
supplies four skip features to two rounds of bidirectional skip fusion
(BSF). A five-stage multi-scale residual (MSR) decoder combines the refined
skips with the bottleneck feature to reconstruct the mask.
Within each MSR block, the three depthwise kernel branches are fused by a
channel-wise discrete Choquet integral \rev{with learned capacities}. Six
prediction heads provide stage-wise supervision during training, and a second
Choquet integral aggregates the five auxiliary losses. Inference uses only the
primary head.

Both integrals replace a fixed additive combination with a learned,
non-additive fuzzy measure, which can express interactions among the combined
sources, including synergy between kernel scales or between supervision levels, or
redundancy among them. Both are initialized \rev{to uniform capacities, which}
reproduce the plain sums, so training starts from \rev{uniform aggregation,
and the capacities are then learned jointly with the network.}

Let $\mathbf{I}\in[0,1]^{3\times H\times W}$ be a B-mode image formed by
replicating the grayscale channel and let
$\mathbf{G}\in\{0,1\}^{1\times H\times W}$ be its mask. BiSF-Net maps
$\mathbf{I}$ to a foreground probability map
$\widehat{\mathbf{Y}}=\sigma(f_{\boldsymbol{\theta}}(\mathbf{I}))$.
Here, $\sigma$ is the sigmoid function. Images and masks are resized to
$224\times224$ using bilinear and nearest-neighbor interpolation, respectively.

\subsubsection{Encoder and feature hierarchy}
The full-resolution stem applies a $3\times3$ convolution, batch normalization
and ReLU (CBR). Each downsampling stage uses max pooling followed by two CBR
blocks. Shallow features retain fine boundary cues and deeper features supply
broader spatial context. Table~\ref{tab:encoder} lists the channel widths and
spatial grids of the five encoder features.

\begin{table}[pos=!htbp]
\centering\small
\caption{Encoder features for a $224\times224$ input.}\label{tab:encoder}
\smallskip
\begin{tabular*}{0.92\linewidth}{@{\extracolsep{\fill}}lccccc@{}}
\toprule
Feature & $\mathbf X_1$ & $\mathbf X_2$ & $\mathbf X_3$ & $\mathbf X_4$ & $\mathbf X_5$ \\
\midrule
Channels & 32 & 64 & 128 & 256 & 256 \\
Spatial grid & $224\times224$ & $112\times112$ & $56\times56$ & $28\times28$ & $14\times14$ \\
Destination & BSF & BSF & BSF & BSF & Bottleneck \\
\bottomrule
\end{tabular*}
\end{table}

\subsection{Bidirectional skip fusion}
\begin{figure}[pos=!htbp]
\centering
\includegraphics[width=\linewidth]{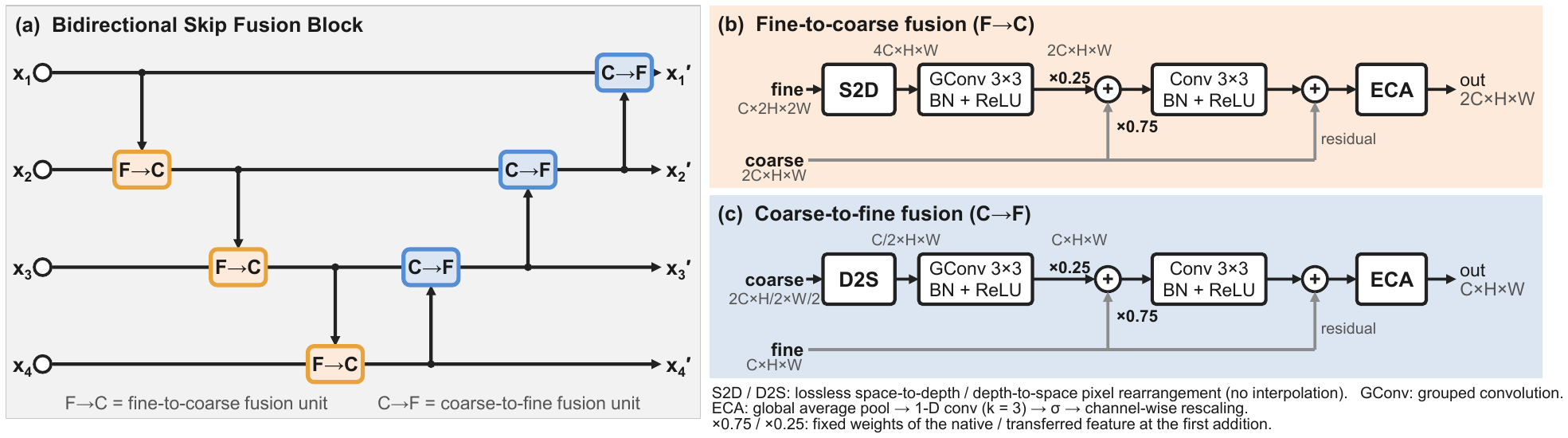}
\caption{\small Bidirectional skip fusion. (a) The two sweeps link four
resolutions; $x_l$ and $x_l'$ denote $\mathbf{X}_l$ and $\mathbf{S}_l$.
(b) The fine-to-coarse (F$\rightarrow$C) unit uses space-to-depth
rearrangement, grouped projection, fixed-weight mixing, residual refinement
and efficient channel attention. (c) The coarse-to-fine (C$\rightarrow$F)
unit uses the complementary depth-to-space path. The labels $\times0.75$
and $\times0.25$ mark the fixed weights of the native and transferred
features at the first addition.}
\label{fig:bsf}
\end{figure}

Direct skip connections can preserve semantic discrepancies between adjacent
levels. Before decoding, BSF exchanges features in a fine-to-coarse
(F$\rightarrow$C) sweep followed by a coarse-to-fine (C$\rightarrow$F)
sweep~\cite{wang2022uctransnet,li2024fusionunet}.
Figure~\ref{fig:bsf} shows one round. BiSF-Net stacks two rounds with
independent parameters.

\subsubsection{Sample-preserving scale rearrangement}

Let $\mathbf{U}\in\mathbb{R}^{C\times2h\times2w}$. The space-to-depth
operator $\mathcal{R}_{\downarrow}$ is defined by
\begin{equation}
[\mathcal{R}_{\downarrow}(\mathbf{U})]_{4c+2i+j,p,q}
=\mathbf{U}_{c,2p+i,2q+j},
\label{sup:eq:s2d}
\end{equation}
where $c\in\{0,\ldots,C-1\}$ and $i,j\in\{0,1\}$. It maps
$C\times2h\times2w$ to $4C\times h\times w$. The inverse permutation
$\mathcal{R}_{\uparrow}$ maps $4C\times h\times w$ back to
$C\times2h\times2w$. At the rearrangement step,
\begin{equation}
\mathcal{R}_{\uparrow}\circ\mathcal{R}_{\downarrow}=\operatorname{Id},
\qquad
\|\mathcal{R}_{\downarrow}(\mathbf{U})\|_2=\|\mathbf{U}\|_2.
\label{sup:eq:rearrange}
\end{equation}
The equalities follow because the operators permute tensor indices without
interpolation or sample selection. Learned projection is subsequently used to
align channel widths.

\begin{table}[pos=!htbp]
\centering\small
\caption{Shapes in an adjacent-scale exchange. The fine feature has $d$ channels
and the coarse grid has size $h\times w$.}
\label{sup:tab:shapes}
\smallskip
\begin{tabular*}{0.91\linewidth}{@{\extracolsep{\fill}}lll@{}}
\toprule
Quantity & Fine-to-coarse & Coarse-to-fine \\
\midrule
Fine feature & $d\!\times\!2h\!\times\!2w$ & $d\!\times\!2h\!\times\!2w$ \\
Coarse feature & $2d\!\times\!h\!\times\!w$ & $2d\!\times\!h\!\times\!w$ \\
Rearranged & $4d\!\times\!h\!\times\!w$ & $d/2\!\times\!2h\!\times\!2w$ \\
Projected & $2d\!\times\!h\!\times\!w$ & $d\!\times\!2h\!\times\!2w$ \\
Output & $2d\!\times\!h\!\times\!w$ & $d\!\times\!2h\!\times\!2w$ \\
\bottomrule
\end{tabular*}
\end{table}

\subsubsection{Efficient channel attention}
Each directional node ends with efficient channel attention
(ECA)~\cite{wang2020eca}. A one-dimensional convolution acts on a global
average-pooled descriptor. For a feature $\mathbf Q$,
\begin{equation}
\operatorname{ECA}(\mathbf{Q})=\mathbf{Q}\odot\sigma\!\left(
\operatorname{Conv1D}_{k=3}(\operatorname{GAP}(\mathbf{Q}))\right),
\label{sup:eq:eca}
\end{equation}
where the learned channel weights are broadcast over the spatial dimensions.

\subsubsection{Directional feature exchange}
Table~\ref{sup:tab:shapes} gives the shape conventions for both directions.
In the projections below, $\delta$ denotes ReLU, $\operatorname{BN}$ denotes
batch normalization, and $\operatorname{GConv}$ denotes a grouped convolution
with $g$ groups.

\textbf{Fine-to-coarse transfer.}
For adjacent features $\mathbf{F}\in\mathbb{R}^{d\times2h\times2w}$ and
$\mathbf{K}\in\mathbb{R}^{2d\times h\times w}$, the fine-to-coarse transfer
is
\begin{equation}
\mathbf{T}_{\downarrow}=\delta\!\left(\operatorname{BN}\left(
\operatorname{GConv}^{4d\rightarrow2d,g=d}_{3\times3}
(\mathcal{R}_{\downarrow}(\mathbf{F}))\right)\right),
\label{sup:eq:ftcproject}
\end{equation}
followed by
\begin{align}
\mathbf{V}_{\downarrow}&=\alpha_{\downarrow}\mathbf{K}
+\beta_{\downarrow}\mathbf{T}_{\downarrow},\notag\\
\Phi_{\downarrow}(\mathbf{F},\mathbf{K})&=\operatorname{ECA}\!\left(
\operatorname{CBR}(\mathbf{V}_{\downarrow})+\mathbf{K}\right).
\label{sup:eq:ftc}
\end{align}

\textbf{Coarse-to-fine transfer.}
The inverse rearrangement and grouped projection restore the fine spatial grid,
\begin{equation}
\mathbf{T}_{\uparrow}=\delta\!\left(\operatorname{BN}\left(
\operatorname{GConv}^{d/2\rightarrow d,g=d/2}_{3\times3}
(\mathcal{R}_{\uparrow}(\mathbf{K}))\right)\right),
\label{sup:eq:ctfproject}
\end{equation}
and
\begin{align}
\mathbf{V}_{\uparrow}&=\alpha_{\uparrow}\mathbf{F}
+\beta_{\uparrow}\mathbf{T}_{\uparrow},\notag\\
\Phi_{\uparrow}(\mathbf{F},\mathbf{K})&=\operatorname{ECA}\!\left(
\operatorname{CBR}(\mathbf{V}_{\uparrow})+\mathbf{F}\right).
\label{sup:eq:ctf}
\end{align}
The mixing coefficients are fixed constants shared by all nodes,
$\alpha_{\downarrow}=\alpha_{\uparrow}=0.75$ for the native feature and
$\beta_{\downarrow}=\beta_{\uparrow}=0.25$ for the transferred feature. Each
node learns how to use the transferred feature through its grouped projection,
CBR and ECA weights.

\subsubsection{Two-round iterative refinement}

Let $\mathbf{S}^{(0)}_l=\mathbf{X}_l$ for $l=1,\ldots,4$. In round
$r\in\{1,2\}$, the inputs are normalized by
\begin{equation}
\mathbf{N}^{(r)}_l=\operatorname{BN}^{(r)}_l
(\mathbf{S}^{(r-1)}_l).
\end{equation}
The chained fine-to-coarse sweep is
\begin{align}
\widetilde{\mathbf{N}}^{(r)}_1&=\mathbf{N}^{(r)}_1,\notag\\
\widetilde{\mathbf{N}}^{(r)}_{l+1}&=\Phi^{(r)}_{\downarrow,l}
(\widetilde{\mathbf{N}}^{(r)}_l,\mathbf{N}^{(r)}_{l+1}),
\quad l=1,2,3,
\label{sup:eq:ftcsweep}
\end{align}
and the chained coarse-to-fine sweep is
\begin{align}
\mathbf{S}^{(r)}_4&=\widetilde{\mathbf{N}}^{(r)}_4,\notag\\
\mathbf{S}^{(r)}_l&=\Phi^{(r)}_{\uparrow,l}
(\widetilde{\mathbf{N}}^{(r)}_l,\mathbf{S}^{(r)}_{l+1}),
\quad l=3,2,1.
\label{sup:eq:ctfsweep}
\end{align}
The final skips are $\mathbf{S}_l=\mathbf{S}^{(2)}_l$. Each node consumes the
updated output of the preceding node, allowing information to traverse all four
resolutions in each direction. The two rounds use independent parameters.

\subsection{Attention-guided MSR decoder}\label{sec:decoder}
\begin{figure}[pos=!htbp]
\centering
\includegraphics[width=0.72\linewidth]{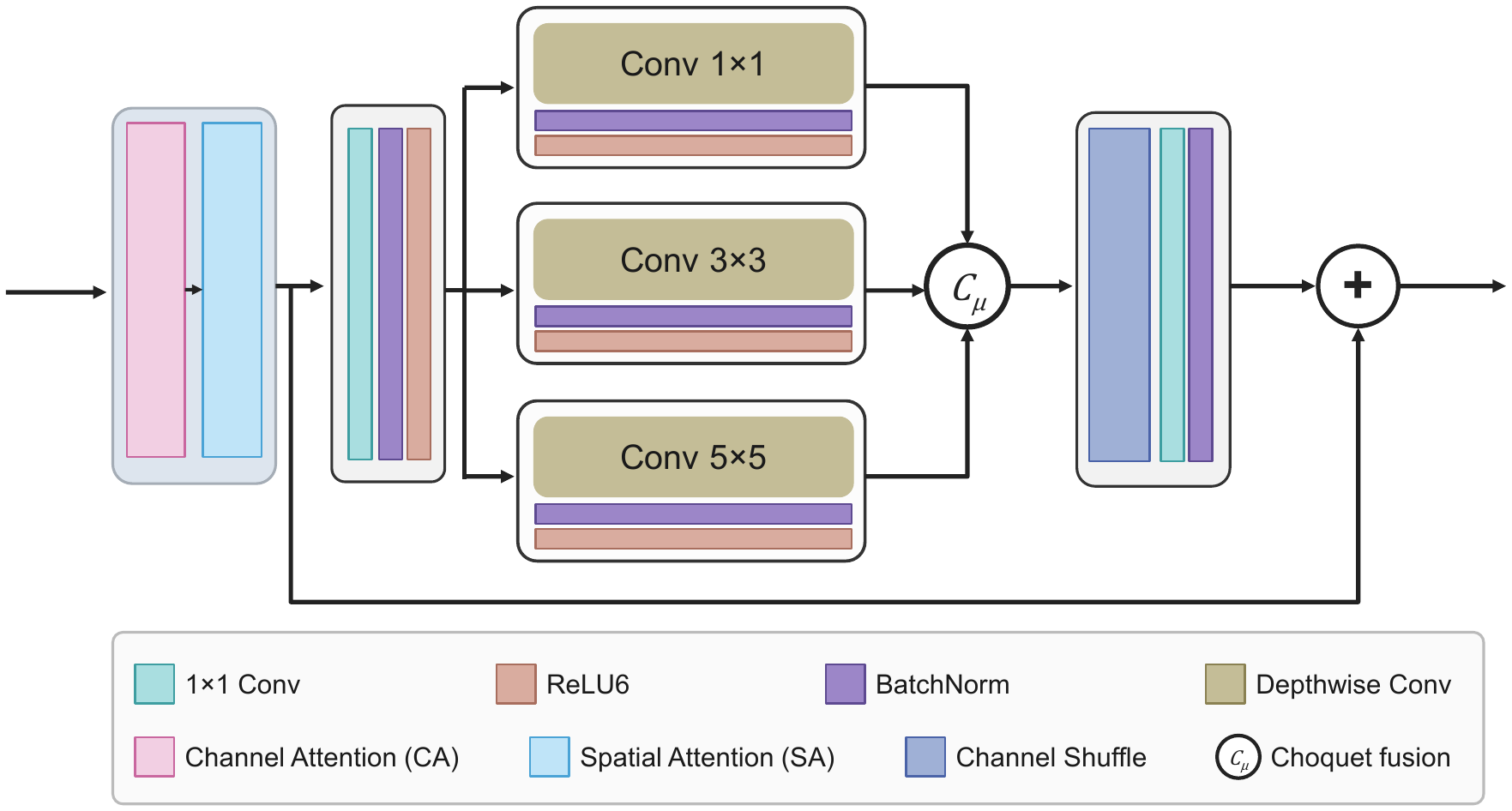}
\caption{\small Multi-scale residual block \rev{with Choquet fusion}. Channel and spatial attention reweight the
input before parallel depthwise convolutions. Channel shuffling and projection
precede the residual addition. The branch outputs are fused by the
channel-wise Choquet integral $\mathcal{C}_{\mu_c}$ of
Section~\ref{sec:choquet-fusion} (node $C_{\mu}$) instead
of being summed. Each branch ends with batch normalization and ReLU6.}
\label{fig:msr}
\end{figure}

Figure~\ref{fig:msr} shows the processing within a decoder stage.
Each decoder stage is an MSR block that integrates channel attention (CA),
spatial attention (SA), and a multi-kernel residual (MKR) transformation~\cite{woo2018cbam,rahman2024emcad,mkunet}. CA combines global average and
maximum pooled descriptors through a shared bottleneck, while SA applies a
$7\times7$ convolution to channel-wise mean and maximum maps. The reweighted
feature is expanded to $2C$ channels and processed by parallel depthwise
$1\times1$, $3\times3$, and $5\times5$ branches. \rev{The} three branch
outputs are fused at every channel and pixel by a discrete Choquet integral
(Section~\ref{sec:choquet-fusion}). The fused
feature is channel-shuffled,
projected to the target width, and added to the residual path.
\begin{equation}
\begin{aligned}
\mathbf{B}_k&=\operatorname{ReLU6}\!\left(\operatorname{BN}\!\left(
\operatorname{DWConv}_{k\times k}(\mathbf{E})\right)\right),
\qquad k\in\{1,3,5\},\\
{}[\mathbf{D}(\mathbf{E})]_{c,p}&=3\,\mathcal{C}_{\mu_c}\!\left(
[\mathbf{B}_1]_{c,p},[\mathbf{B}_3]_{c,p},[\mathbf{B}_5]_{c,p}\right),\\
\operatorname{MSR}(\mathbf{Q})&=\operatorname{BN}\!\left(
\operatorname{Conv}_{1\times1}(\pi_g[\mathbf{D}(\mathbf{E})])\right)
+\rho(\mathbf{Q}),
\end{aligned}
\label{eq:compact_msr}
\end{equation}
where $\mathbf{Q}$ is the block input after channel and spatial
attention, $\mathbf{E}$ is its expansion to $2C$ channels, $\mathbf{B}_k$ is
the output of the $k\times k$ branch, $c$ and $p$ index channels and pixels,
$\mathcal{C}_{\mu_c}$ is the Choquet integral of
Section~\ref{sec:choquet-fusion} with the capacity $\mu_c$ of channel $c$,
$\pi_g$ denotes channel shuffling, and $\rho$ is an identity or $1\times1$
projection. The first four decoder outputs are bilinearly upsampled and added
to $\mathbf{S}_4,\ldots,\mathbf{S}_1$. A fifth MSR block refines the
full-resolution feature. Element-wise addition preserves the stage width and
avoids concatenation-induced channel expansion.

\subsubsection{Choquet multi-kernel fusion}
\label{sec:choquet-fusion}

Let $\mathcal{K}=\{1,3,5\}$ index the branches. At channel $c$ and pixel $p$
of an MSR block, write $x_k=[\mathbf{B}_k]_{c,p}$. ReLU6 bounds these values
to $[0,6]$. A capacity (fuzzy measure) $\mu_c$ assigns a weight
$\mu_c(A)\in[0,1]$ to every subset $A\subseteq\mathcal{K}$ of branches, with
$\mu_c(\emptyset)=0$, $\mu_c(\mathcal{K})=1$, and $\mu_c(A)\le\mu_c(A')$
whenever $A\subseteq A'$. The capacity need not be additive, so
$\mu_c(\{1,3\})$ may differ from $\mu_c(\{1\})+\mu_c(\{3\})$. The discrete
Choquet integral~\cite{choquet1954capacities,grabisch1996fuzzy} sorts the
inputs as $x_{(1)}\le x_{(2)}\le x_{(3)}$ (parenthesized subscripts denote
rank, not kernel size) and weights each increment by the capacity of the
branches that reach it.
\begin{equation}
\mathcal{C}_{\mu_c}(x_1,x_3,x_5)=\sum_{r=1}^{3}
\left(x_{(r)}-x_{(r-1)}\right)\mu_c\!\left(A_{(r)}\right),
\qquad x_{(0)}=0,
\label{eq:choquet_sort}
\end{equation}
where $A_{(r)}$ is the set of branches whose values occupy sorted positions
$r$ to 3. With an additive capacity, the integral reduces to a weighted sum.
The fusion evaluates the integral in its equivalent M\"obius
form~\cite{grabisch1997korder}, which needs only element-wise minima, so
neither sorting nor a differentiable sorting approximation is required.
\begin{equation}
\mathcal{C}_{\mu_c}(x_1,x_3,x_5)=\sum_{\emptyset\neq A\subseteq\mathcal{K}}
m_c(A)\min_{k\in A}x_k,
\qquad
m_c(A)=\sum_{A'\subseteq A}(-1)^{|A|-|A'|}\mu_c(A').
\label{eq:choquet_mobius}
\end{equation}
A positive M\"obius mass $m_c(A)$ on a pair or on the triple rewards agreement
between kernel sizes (synergy), whereas a negative mass favors a single strong
branch (redundancy).

\textbf{Capacity parameterization.} Each expanded channel $c$ has seven
learnable parameters $\boldsymbol{\phi}_c\in\mathbb{R}^{7}$, one per non-empty
subset of branches. The capacity is monotone and normalized by construction.
\begin{equation}
g_c(\emptyset)=0,\qquad
g_c(A)=\max_{k\in A}g_c(A\setminus\{k\})+\operatorname{softplus}(\phi_{c,A}),\qquad
\mu_c(A)=\frac{g_c(A)}{g_c(\mathcal{K})},
\label{eq:capacity}
\end{equation}
where the subsets are evaluated in order of increasing size, so that $g_c$ is
already available for every subset obtained by removing one branch. Because
softplus is positive, $g_c(A)$ strictly exceeds each of these values. Chaining
such steps gives $\mu_c(A)\le\mu_c(A')$ for all $A\subseteq A'$, and the
normalization gives ${\mu_c(\emptyset)=0}$ and ${\mu_c(\mathcal{K})=1}$. The
integral is multiplied by $|\mathcal{K}|=3$ in $\mathbf{D}(\mathbf{E})$. At
initialization, $\boldsymbol{\phi}_c=\mathbf{0}$ and every increment equals
$\ln2$, so $\mu_c(A)=|A|/3$, the M\"obius masses are $1/3$ on the single
branches and zero elsewhere, and
$\mathbf{D}(\mathbf{E})=\mathbf{B}_1+\mathbf{B}_3+\mathbf{B}_5$, the \rev{plain
branch sum}. A block with input width $C$ has $2C$ expanded
channels and therefore $14C$ capacity parameters. Over the five blocks
($C=256,256,128,64,32$), the capacities add 10,304 parameters\rev{, 0.21\% of
the 4.98\,M network parameters}. The training-only loss capacity is counted
separately. \rev{The decoder capacities are} trained jointly
with the network and are used at inference.

\subsection{Stage-wise supervision and structure-aware objective}
\label{sec:supervision}\label{sec:loss}
The primary head reads the final decoder feature. Four auxiliary heads read
the upsampled decoder features before skip addition. A fifth auxiliary head
reads the encoder bottleneck. Each auxiliary head applies a $1\times1$
convolution and resizes its logits to the input grid. All six heads use the
same target mask.

For head $j$, let $\mathbf{Z}_j$ denote its logit map. The boundary weight
map emphasizes local mask transitions,
\begin{equation}
\boldsymbol{\Omega}=1+5\left|
\operatorname{AvgPool}_{31\times31}(\mathbf{G})-\mathbf{G}\right|.
\end{equation}
For head $j\in\{0,\ldots,5\}$, where $j=0$ is the primary head, the
structure loss is
\begin{equation}
\ell_j=
\mathcal{L}_{\mathrm{wBCE}}(\mathbf{Z}_j,\mathbf{G})+
\mathcal{L}_{\mathrm{wIoU}}(\mathbf{Z}_j,\mathbf{G}),
\label{eq:head_loss}
\end{equation}
where $\mathcal{L}_{\mathrm{wBCE}}$ and $\mathcal{L}_{\mathrm{wIoU}}$ denote
weighted binary cross-entropy and weighted soft-IoU, respectively~\cite{wei2020f3net,fan2020pranet}.

\subsubsection{Choquet aggregation of the auxiliary losses}
\label{sec:choquet-loss}

\rev{The} primary loss retains unit weight. The five auxiliary losses
$\ell_1,\ldots,\ell_5$ are aggregated by a discrete Choquet integral.
\begin{equation}
\begin{aligned}
\mathcal{L}_{\mathrm{total}}&=\ell_0+5\,\mathcal{C}_{\nu}(\ell_1,\ldots,\ell_5),\\
\mathcal{C}_{\nu}(\ell_1,\ldots,\ell_5)&=\sum_{r=1}^{5}
\left(\ell_{(r)}-\ell_{(r-1)}\right)\nu\!\left(J_{(r)}\right),
\qquad \ell_{(0)}=0,
\end{aligned}
\label{eq:loss_choquet}
\end{equation}
where $\ell_{(1)}\le\cdots\le\ell_{(5)}$ are the auxiliary losses in
ascending order and $J_{(r)}$ is the set of heads at sorted positions $r$ to
5. The capacity $\nu$ on the set $\mathcal{J}=\{1,\ldots,5\}$ of auxiliary
heads is built from 31 learnable parameters $\boldsymbol{\psi}$, one per
non-empty subset, with the monotone construction of
Section~\ref{sec:choquet-fusion}. In particular, $g_{\boldsymbol{\psi}}(\emptyset)=0$,
${g_{\boldsymbol{\psi}}(J)=\max_{j\in J}g_{\boldsymbol{\psi}}(J\setminus\{j\})
+\operatorname{softplus}(\psi_J)}$, and
$\nu_{\boldsymbol{\psi}}(J)=g_{\boldsymbol{\psi}}(J)/g_{\boldsymbol{\psi}}(\mathcal{J})$.
It is mixed with a fixed uniform floor.
\begin{equation}
\nu(J)=(1-\varepsilon)\,\nu_{\boldsymbol{\psi}}(J)+\varepsilon\,\frac{|J|}{5},
\qquad \varepsilon=0.5.
\label{eq:loss_capacity}
\end{equation}
For a fixed ordering, the integral is linear in the losses,
$\mathcal{C}_{\nu}=\sum_{r=1}^{5}\ell_{(r)}\,[\nu(J_{(r)})-\nu(J_{(r+1)})]$
with $J_{(6)}=\emptyset$, so the head at rank $r$ receives the gradient weight
$w_{(r)}=5\,[\nu(J_{(r)})-\nu(J_{(r+1)})]$. Because the integral is also
linear in the capacity,
$w_{(r)}=0.5+2.5\,[\nu_{\boldsymbol{\psi}}(J_{(r)})-\nu_{\boldsymbol{\psi}}(J_{(r+1)})]$,
and the bracket lies in $[0,1]$ because $\nu_{\boldsymbol{\psi}}$ is monotone
and normalized. The floor therefore bounds every weight to
$0.5\le w_{(r)}\le3$, and the five weights sum to $5\,\nu(\mathcal{J})=5$. The
total weight of the six heads therefore remains 6, as in the uniform
objective, and no auxiliary head can be switched off. With
$\boldsymbol{\psi}=\mathbf{0}$, $\nu(J)=|J|/5$ and $5\,\mathcal{C}_{\nu}$
equals the plain sum of the auxiliary losses, so training starts from the
uniform six-head objective\rev{,
$\mathcal L_{\mathrm{total}}=\sum_{j=0}^5\ell_j$}. The sort form is used here because the inputs are
five scalars per optimization step. \rev{The} parameters
$\boldsymbol{\psi}$ are held fixed for the first three epochs and are then optimized with the network
(Section~\ref{sec:optimization}). They are used only during training.

\subsection{\texorpdfstring{\rev{Scale- and degradation-aware training}}{Scale- and degradation-aware training}}
Training combines joint geometric transformations of the image and mask,
image-only degradation, and sequential replay of each mini-batch at three
scales. Each replay updates the network parameters once.

\subsubsection{Geometric and ultrasound augmentation}
Random horizontal and vertical flips and rotations by multiples of
$90^\circ$ are applied jointly to each image and mask. The image remains
clean with probability $1/2$. Otherwise, one of the following degradations
is selected uniformly. Each has an unconditional probability of $1/6$.
A new transformation and severity are drawn at every call. These
degradations leave the mask unchanged. \rev{A degradation-aware design has
likewise improved the robustness of lightweight object detectors in
adverse weather~\cite{park2026degradation}.}

\textbf{Multiplicative speckle.} Noise scales with image intensity,
\begin{equation}
\mathbf{I}'=\operatorname{clip}_{[0,1]}
(\mathbf{I}+\mathbf{I}\odot\boldsymbol{\epsilon}),\quad
\epsilon_p\sim\mathcal{N}(0,\sigma^2),\quad
\sigma\sim\mathcal{U}(0.05,0.20).
\end{equation}

\textbf{Gaussian blur.} The kernel size is $k\in\{3,5,7\}$ and the standard
deviation is sampled from $\sigma_b\sim\mathcal{U}(0.5,2.0)$.

\textbf{Contrast reduction.} Intensities are rescaled around the per-channel
spatial mean $\boldsymbol{\mu}$,
\begin{equation}
\mathbf{I}'=\operatorname{clip}_{[0,1]}
(\gamma(\mathbf{I}-\boldsymbol{\mu})+\boldsymbol{\mu}),\quad
\gamma\sim\mathcal{U}(0.4,1.0).
\end{equation}

\subsubsection{Sequential multi-scale replay}
Each mini-batch is replayed at nominal factors
$\mathcal S=\{0.75,1.0,1.25\}$. With a base side length of $H_0=224$,
rounding to a multiple of 32 gives
\begin{equation}
h_s=32\operatorname{round}\!\left(\frac{sH_0}{32}\right),
\qquad h_s\in\{160,224,288\}.
\end{equation}
Images use bilinear resizing and masks use nearest-neighbor resizing.
At each scale $s$, an AdamW update~\cite{loshchilov2019adamw} is completed
before the next scale is processed.
\begin{align}
\mathbf{g}_s&=\nabla_{\boldsymbol{\theta}}
\mathcal{L}_{\mathrm{total}}(f_{\boldsymbol{\theta}}(\mathbf{I}^{(s)}),
\mathbf{G}^{(s)}),\notag\\
\boldsymbol{\theta}&\leftarrow\operatorname{AdamWStep}
(\boldsymbol{\theta},\mathbf{g}_s),\quad s\in\mathcal{S}.
\end{align}
\rev{Here,} $\boldsymbol{\theta}$ includes the
decoder fusion capacities $\boldsymbol{\phi}$\rev{, and from} the fourth epoch onward, the same AdamW step also
updates the loss capacity $\boldsymbol{\psi}$ with
$\nabla_{\boldsymbol{\psi}}\mathcal{L}_{\mathrm{total}}$.

\subsubsection{Optimization and checkpoint selection}
\label{sec:optimization}
Training starts from random initialization and uses independent seeds
42, 43 and 44. Architecture widths, loss settings, augmentation ranges
and checkpoint selection rules remain fixed across runs.
Table~\ref{tab:training} lists the optimization settings. \rev{The network
weights follow the protocol applied to every compared model
(Supplementary Section~S2); only the capacity parameters have their own
learning rate, weight decay and warm-up.}

\begin{table}[pos=!htbp]
\centering\small
\caption{Optimization settings for \rev{BiSF-Net}.}\label{tab:training}
\smallskip
\begin{tabular}{@{}p{.30\linewidth}p{.64\linewidth}@{}}
\toprule
Setting & Specification \\
\midrule
Optimizer and batch size & AdamW with \rev{16} images per mini-batch. The three
parameter groups comprise the remaining network weights ($\boldsymbol{\theta}$ without
$\boldsymbol{\phi}$), the decoder fusion capacities $\boldsymbol{\phi}$ and the
loss capacity $\boldsymbol{\psi}$ \\
Initial learning rate & $10^{-4}$ for the network weights and $10^{-3}$ for
$\boldsymbol{\phi}$ and $\boldsymbol{\psi}$ \\
Weight decay & $10^{-4}$ for the network weights and none for
$\boldsymbol{\phi}$ and $\boldsymbol{\psi}$ \\
Learning rate schedule & Cosine decay to $10^{-7}$ over \rev{at most} 200
epochs for all groups, updated once per epoch \\
Gradient clipping & Clip the norm to 0.5 after each scale replay,
jointly over all of $\boldsymbol{\theta}$ (including $\boldsymbol{\phi}$).
$\boldsymbol{\psi}$ is not clipped \\
Loss-capacity warm-up & $\boldsymbol{\psi}$ is held at
$\mathbf{0}$ for epochs 1--3 \\
Early stopping & \leavevmode\rev{Validation Dice is monitored with a
patience of 15 epochs} \\
Checkpoint selection & \leavevmode\rev{The checkpoint with the highest
validation Dice is retained} \\
\bottomrule
\end{tabular}
\end{table}

\subsection{Inference}\label{sec:infer}
Inference uses only the primary prediction head. \rev{The} decoder fusion
capacities $\boldsymbol{\phi}$ are part of the inference network, whereas the
five auxiliary heads and the loss capacity $\boldsymbol{\psi}$ are used only
in training. The foreground probability
map is restored to the original image dimensions. The fixed foreground
threshold is $0.50$.

\section{Experimental design}
\label{sec:experiments}
\subsection{Datasets and splits}
BiSF-Net was evaluated on the public TN3K and DDTI thyroid-ultrasound datasets.
TN3K contains 3{,}493 B-mode images from 2{,}421 patients. Its official split
provides 2{,}879 development and 614 test images, with 2{,}303/576 images used
for training/validation~\citep{gong2021tn3k,gong2023trfe}. DDTI contains 637
image--mask pairs and was evaluated by five-fold
cross-validation~\citep{pedraza2015ddti}. TN3K-to-DDTI transfer was assessed before and after
limited-label adaptation. All inputs were resized to $224\times224$. Complete
split and preprocessing details are provided in Supplementary Section~S2.

\subsection{\texorpdfstring{\rev{Evaluated model}}{Evaluated model}}
\label{sec:config}
\rev{All BiSF-Net results in the tables, figures and discussion that follow
were obtained with the network of Section~\ref{sec:method}, including the
learned Choquet fusion of Section~\ref{sec:choquet-fusion} and the learned
Choquet loss aggregation of Section~\ref{sec:choquet-loss}. The network has
4.98\,M parameters.} The benchmark used seeds 42, 43 and 44, batches of 16,
and the checkpoint with the highest validation Dice. Supplementary
Section~S2 details that training procedure\rev{, and
Table~\ref{tab:training} lists the settings for the capacity parameters}.

\section{Results}
\label{sec:results}

All models were trained independently using three seeds under the same data,
optimization, noise-aware augmentation, and inference protocol. The tables
report averages across the three runs. Regional overlap was assessed by Dice similarity
coefficient (DSC), intersection over union (IoU), precision, and recall;
boundary, surface, and probability quality were assessed by HD95, average
symmetric surface distance (ASSD), surface Dice, boundary F1, Brier score, and
expected calibration error~\citep{taha2015metrics,guo2017calibration}.
Supplementary Sections~S2--S3 provide the complete protocol, definitions, and
aggregation rules. The results address construction, accuracy and resource
use, external validation, transfer, degradation response, and visual behavior.

\begin{table}[pos=!htbp]
\centering
\caption{Cumulative construction study on TN3K~\citep{gong2021tn3k}.
Checkmarks identify the active elements, and adjacent rows represent
cumulative configurations. Results are averaged across seeds 42, 43 and 44.
DSC is the image-wise mean\,$\pm$\,population standard deviation.
MKR: multi-kernel residual core; CA and SA: channel and spatial attention;
FullDS: full deep supervision; MST: multi-scale training by sequential
replay; NAA: noise-aware (degradation) augmentation.}
\label{tab:ablation}
\footnotesize
\setlength{\tabcolsep}{3pt}
\begin{tabular*}{\linewidth}{@{\extracolsep{\fill}}lcccccccccc@{}}
\toprule
Configuration & BSF & MKR & CA & SA & FullDS & MST & NAA & Params (M)\,$\downarrow$ & DSC\,$\uparrow$ & IoU\,$\uparrow$ \\
\midrule
$\mathcal{V}_0$ (baseline)            &            &            &            &            &            &            &            & 4.13 & 0.8241\sd{0.2002} & 0.7399 \\
$\mathcal{V}_1$ (+BSF)                & \checkmark &            &            &            &            &            &            & 6.11 & 0.8391\sd{0.1954} & 0.7543 \\
$\mathcal{V}_2$ (decoder $\rightarrow$ MKR) & \checkmark & \checkmark &   &            &            &            &            & 4.96 & 0.8412\sd{0.1924} & 0.7575 \\
$\mathcal{V}_3$ (+CA+SA; full MSR)    & \checkmark & \checkmark & \checkmark & \checkmark &            &            &            & 4.98 & 0.8445\sd{0.1753} & 0.7609 \\
$\mathcal{V}_4$ (+FullDS+MST)         & \checkmark & \checkmark & \checkmark & \checkmark & \checkmark & \checkmark &            & 4.98 & 0.8565\sd{0.1583} & 0.7754 \\
$\mathcal{V}_5$ (+NAA; BiSF-Net)      & \checkmark & \checkmark & \checkmark & \checkmark & \checkmark & \checkmark & \checkmark & 4.98 & \textbf{0.8659}\sd{0.1413} & \textbf{0.7847} \\
\bottomrule
\end{tabular*}
\end{table}

\begin{table}[pos=!htbp]
\centering
\caption{Common-protocol comparison of reproduced models on
TN3K~\citep{gong2021tn3k}. Results are averaged across seeds 42, 43 and 44.
DSC is the image-wise mean\,$\pm$\,population standard deviation. Bold and
underline denote the best and second-best values.}
\label{tab:sota}
\footnotesize
\begin{tabular*}{\linewidth}{@{\extracolsep{\fill}}lccccc@{}}
\toprule
Method & Params (M)\,$\downarrow$ & DSC\,$\uparrow$ & IoU\,$\uparrow$ & Precision\,$\uparrow$ & Recall\,$\uparrow$ \\
\midrule
MK-UNet~\citep{mkunet}                       & 0.32   & 0.8060\sd{0.2002} & 0.7124 & 0.8129 & 0.8555 \\
\nameYOLO{}~\citep{yoloseg2026}              & 1.81   & 0.8209\sd{0.1945} & 0.7316 & 0.8182 & 0.8824 \\
FusionU-Net~\citep{li2024fusionunet}         & 5.50   & 0.8283\sd{0.1892} & 0.7409 & 0.8408 & 0.8703 \\
nnWNet~\citep{nnwnet}                        & 7.04   & 0.8296\sd{0.1974} & 0.7447 & 0.8419 & 0.8763 \\
\nameMamba{}~\citep{wang2024mambaunet}       & 19.12  & 0.8379\sd{0.1772} & 0.7515 & 0.8332 & 0.8910 \\
MSDUNet~\citep{msdunet}                      & 22.17  & 0.8251\sd{0.1880} & 0.7361 & 0.8324 & 0.8714 \\
MDPNet~\citep{mdpnet}                        & 25.04  & 0.8241\sd{0.1914} & 0.7355 & 0.8098 & \rev{\underline{0.8926}} \\
\nameTransAtt{}~\citep{chen2023transattunet} & 25.97  & 0.8375\sd{0.1860} & 0.7534 & 0.8345 & 0.8855 \\
EMCAD~\citep{rahman2024emcad}                & 26.76  & \underline{0.8507}\sd{0.1722} & \underline{0.7697} & \textbf{0.8608} & 0.8830 \\
\nameSwin{}~\citep{cao2022swinunet}          & 27.61  & 0.8289\sd{0.1949} & 0.7430 & 0.8312 & 0.8768 \\
PraNet~\citep{fan2020pranet}                 & 32.55  & 0.8474\sd{0.1849} & 0.7677 & 0.8547 & 0.8876 \\
CFCM-Net~\citep{cfcmnet}                     & 86.99  & 0.8288\sd{0.1906} & 0.7417 & 0.8221 & 0.8868 \\
TransUNet~\citep{chen2021transunet}          & 105.28 & 0.8451\sd{0.1699} & 0.7603 & 0.8486 & 0.8869 \\
\midrule
\textbf{BiSF-Net (ours)}                     & 4.98   & \textbf{0.8659}\sd{0.1413} & \textbf{0.7847} & \underline{0.8583} & \textbf{0.9075} \\
\bottomrule
\end{tabular*}
\end{table}

\subsection{Ablation study}
\label{sec:ablation}
Table~\ref{tab:ablation} traces the cumulative construction from a plain
encoder--decoder to BiSF-Net. Adding BSF produces the largest improvement
among the architectural additions, indicating that bidirectional exchange
across encoder resolutions is the principal source of the architectural gain.
Its added complexity reflects the projections and refinement nodes needed to
reconcile shallow spatial detail with deeper semantic context. Replacing the
dense decoder with the multi-kernel residual (MKR) core retains this benefit
while reducing model size because parallel depthwise branches provide
receptive-field diversity economically. Channel attention (CA) and spatial
attention (SA), which complete the MSR block, further improve reconstruction
by emphasizing lesion-responsive channels and locations before multi-kernel
processing. Stage-wise supervision, multi-scale replay, and degradation
augmentation then reinforce these modules across decoder stages, spatial
scales, and image conditions. Thus, BSF strengthens cross-scale reconciliation,
whereas MSR improves mask reconstruction while recovering much of the added
resource cost.

\subsection{Comparison with state-of-the-art methods}
\label{sec:sota}
\begin{figure}[pos=!htbp]
\centering
\subfloat[]{\includegraphics[width=0.47\textwidth]{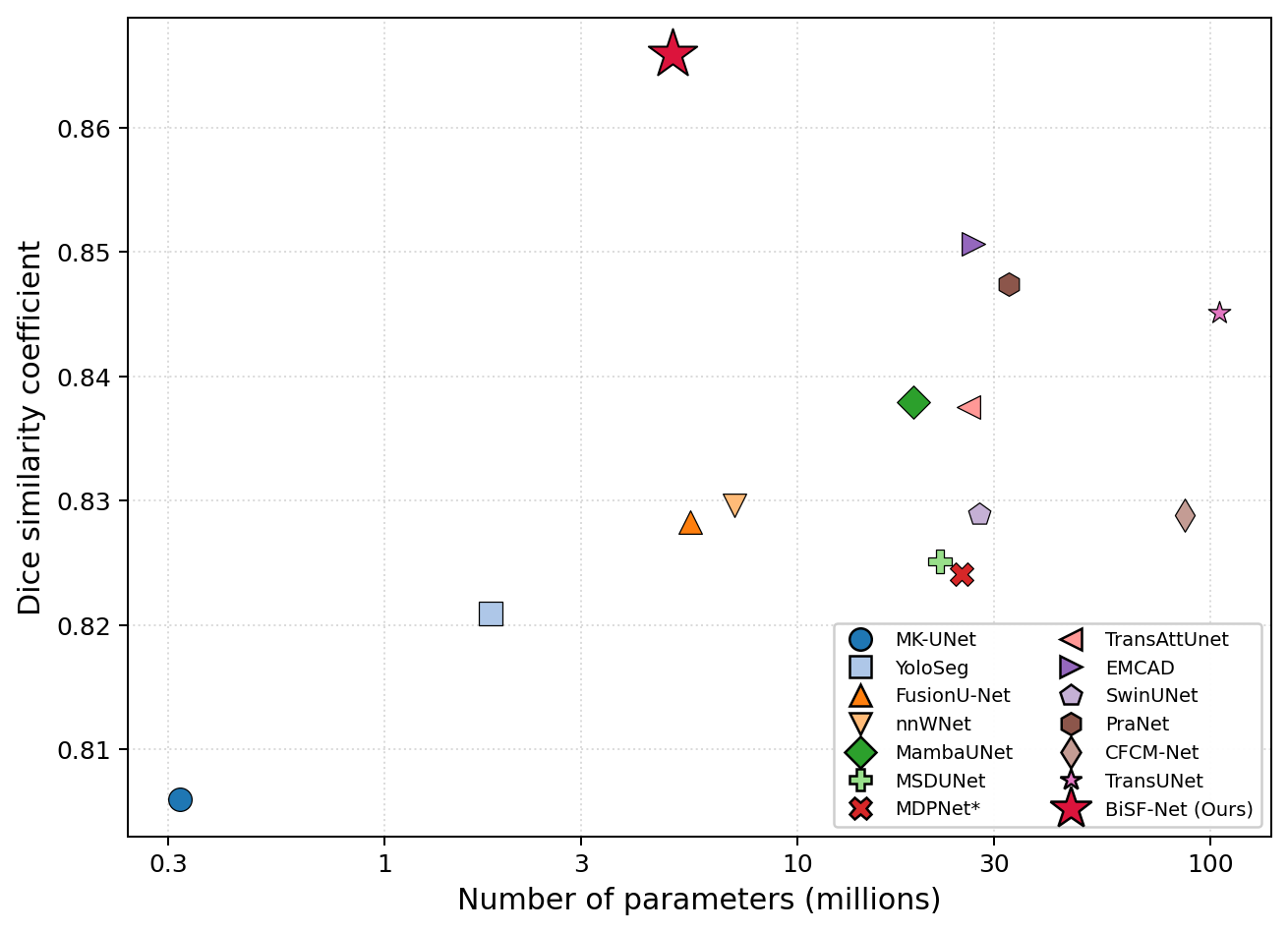}%
\label{fig:efficiency-params}}
\hspace{0.03\textwidth}
\subfloat[]{\includegraphics[width=0.47\textwidth]{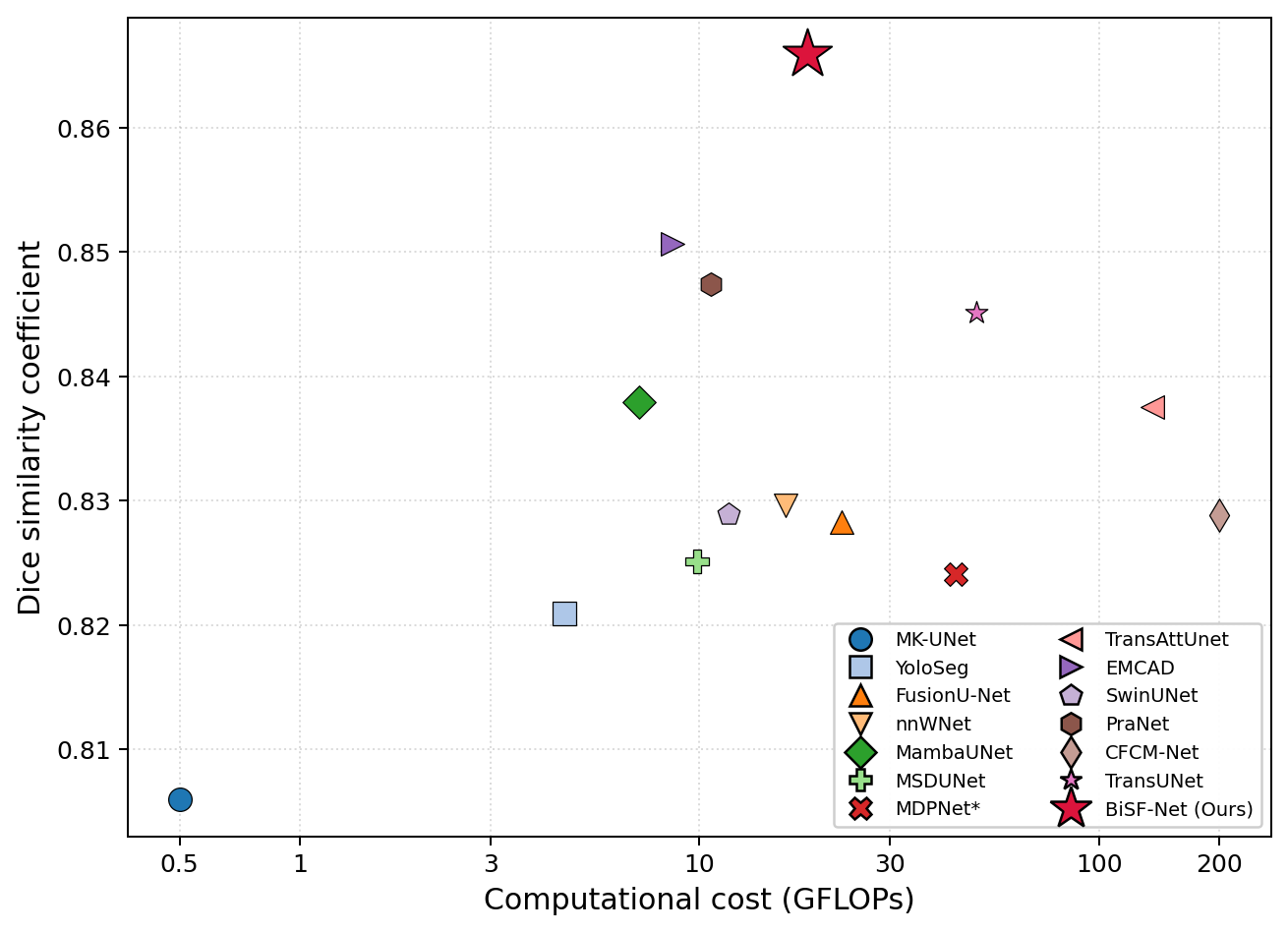}%
\label{fig:efficiency-compute}}
\caption{Accuracy--resource comparison on TN3K~\citep{gong2021tn3k} for the
reproduced models in Table~\ref{tab:sota}. (a) DSC versus trainable parameters.
(b) DSC versus computational cost measured using THOP. Multiply--accumulate
counts are converted using $1$ MAC $=2$ FLOPs for a single forward pass at
$224\!\times\!224$ resolution. Both horizontal axes use a logarithmic scale.}
\label{fig:efficiency}
\end{figure}

Table~\ref{tab:sota} compares BiSF-Net with architecture-diverse convolutional,
transformer, local--global, and state-space segmentation models reproduced
under the same data, optimization, and inference protocol. The set includes
compact networks, thyroid-specific methods, and high-capacity reference
architectures. Table~\ref{tab:sota-published} separately compares BiSF-Net with
verified results reported by recent TN3K studies, while
Figure~\ref{fig:efficiency} relates DSC to parameter count and computation.

\begin{table}[pos=!htbp]
\centering
\caption{Comparison with verified values reported by prior methods on
TN3K~\citep{gong2021tn3k}. Values are copied from the cited publications.
Bold and underline denote the best and second-best values.}
\label{tab:sota-published}
\footnotesize
\begin{tabular*}{0.62\linewidth}{@{\extracolsep{\fill}}lccc@{}}
\toprule
Method & Year & DSC\,$\uparrow$ & IoU\,$\uparrow$ \\
\midrule
DPAM-UNet++~\citep{dong2024dpam}      & 2024 & 0.8310 & 0.7451 \\
STU$^3$Net~\citep{deng2024stu3net}    & 2024 & 0.8368 & 0.7416 \\
MAXed-Net~\citep{usman2024intelligent}      & 2024 & \underline{0.8525} & 0.7528 \\
DAC-Net~\citep{yang2024dacnet}        & 2024 & 0.8522 & 0.7425 \\
Improved V-Net~\citep{yetginler2025vnet} & 2025 & 0.8388 & 0.7550 \\
KTUNet~\citep{liu2025ktunet}          & 2025 & 0.8249 & 0.7367 \\
GDSSA-Net~\citep{farooq2025gdssa}     & 2025 & 0.8427 & 0.7303 \\
RCGA-UNet-DS~\citep{jeem2026rcga}     & 2026 & 0.8461 & \underline{0.7661} \\
\midrule
\textbf{BiSF-Net (ours)}              & 2026 & \textbf{0.8659} & \textbf{0.7847} \\
\bottomrule
\end{tabular*}
\end{table}

BiSF-Net ranks first for regional overlap and lesion coverage while maintaining
near-leading foreground selectivity. This combination indicates that the
framework recovers more of the lesion without introducing excessive false
foreground. BSF reduces the discrepancy between shallow spatial features and
deeper contextual features before decoding, while the complete MSR block uses
attention-guided multi-kernel processing to accommodate different nodule
sizes. In Figure~\ref{fig:efficiency}, BiSF-Net occupies a favorable region of
both accuracy--resource planes because capacity is concentrated in skip
refinement and decoder reconstruction rather than in a large global encoder.
The verified reported-value comparison supports the same framework-level
interpretation across independently published studies.

\subsection{In-domain validation on the external benchmark}
\label{sec:ddti-eval}
On DDTI (Table~\ref{tab:ddti}), BiSF-Net again leads the regional-overlap
measures and remains near the best results for both precision and recall. The
joint behavior of these complementary measures indicates a balanced foreground
response rather than improvement obtained by favoring either conservative or
expansive masks. This consistency supports the proposed combination: BSF
reconciles lesion structure across encoder scales, whereas attention-guided
multi-kernel processing within MSR adapts reconstruction to variations in
nodule size, echogenicity, and boundary clarity.

\begin{table}[pos=!htbp]
\centering
\caption{Five-fold comparison on DDTI~\citep{pedraza2015ddti}, averaged
across seeds 42, 43 and 44. DSC is the image-wise mean\,$\pm$\,population
standard deviation. Bold and underline denote the best and second-best
values.}
\label{tab:ddti}
\footnotesize
\begin{tabular*}{\linewidth}{@{\extracolsep{\fill}}lccccc@{}}
\toprule
Method & Params (M)\,$\downarrow$ & DSC\,$\uparrow$ & IoU\,$\uparrow$ & Precision\,$\uparrow$ & Recall\,$\uparrow$ \\
\midrule
MK-UNet~\citep{mkunet}                       & 0.32   & 0.6973\sd{0.1809} & 0.5626 & 0.6697 & 0.8202 \\
\nameYOLO{}~\citep{yoloseg2026}              & 1.81   & 0.7631\sd{0.2042} & 0.6533 & 0.7598 & 0.8398 \\
FusionU-Net~\citep{li2024fusionunet}         & 5.50   & 0.7815\sd{0.1726} & 0.6690 & 0.7815 & 0.8349 \\
nnWNet~\citep{nnwnet}                        & 7.04   & 0.7593\sd{0.1933} & 0.6440 & 0.7445 & 0.8434 \\
\nameMamba{}~\citep{wang2024mambaunet}       & 19.12  & 0.7924\sd{0.1901} & 0.6880 & 0.7929 & 0.8386 \\
MSDUNet~\citep{msdunet}                      & 22.17  & 0.7233\sd{0.2070} & 0.6024 & 0.7151 & 0.8085 \\
MDPNet~\citep{mdpnet}                        & 25.04  & 0.7870\sd{0.1812} & 0.6793 & 0.7534 & 0.8804 \\
\nameTransAtt{}~\citep{chen2023transattunet} & 25.97  & 0.7928\sd{0.1618} & 0.6826 & 0.7688 & \textbf{0.8893} \\
EMCAD~\citep{rahman2024emcad}                & 26.76  & \underline{0.8301}\sd{0.1392} & \underline{0.7301} & \textbf{0.8385} & 0.8635 \\
\nameSwin{}~\citep{cao2022swinunet}          & 27.61  & 0.7847\sd{0.1918} & 0.6776 & 0.7957 & 0.8164 \\
PraNet~\citep{fan2020pranet}                 & 32.55  & 0.8112\sd{0.1768} & 0.7119 & 0.8234 & 0.8467 \\
CFCM-Net~\citep{cfcmnet}                     & 86.99  & 0.7948\sd{0.1658} & 0.6864 & 0.7931 & 0.8511 \\
TransUNet~\citep{chen2021transunet}          & 105.28 & 0.8213\sd{0.1562} & 0.7206 & 0.8155 & 0.8714 \\
\midrule
\textbf{BiSF-Net (ours)}                     & 4.98   & \textbf{0.8368}\sd{0.1492} & \textbf{0.7423} & \underline{0.8355} & \underline{0.8853} \\
\bottomrule
\end{tabular*}
\end{table}

\subsection{Boundary and calibration analysis}
\label{sec:extended_results}

Table~\ref{tab:extended_tn3k} complements regional overlap with boundary
distance, surface agreement, and calibration measures. HD95 and ASSD are
reported in pixels on the common resized grid as median and interquartile range;
the remaining entries are image-wise means.

BiSF-Net obtains the best result for every reported boundary, surface, and
calibration measure. Shorter boundary distances together with stronger surface
agreement show that the regional-overlap advantage is accompanied by more
accurate contour placement. The improved calibration measures further indicate
that the predicted probabilities are more consistent with the observed
foreground frequency. These complementary gains are compatible with the
framework design: BSF reintroduces fine spatial detail after cross-scale
semantic reconciliation, while channel and spatial attention within MSR
suppress irrelevant responses before multi-kernel reconstruction. Reliability
diagrams and bin-wise interpretation are provided in Supplementary Section~S4.

\begin{table}[pos=!htbp]
\centering
\caption{TN3K boundary and calibration comparison~\citep{gong2021tn3k},
averaged across seeds 42, 43 and 44. HD95 and ASSD are median
[interquartile range] in pixels on the $224\times224$ grid; the remaining
entries are image-wise means. SD$_2$: surface Dice; BF$_2$: boundary F1,
both at a 2-pixel tolerance; ECE$_{15}^{\mathrm{global}}$: pooled global
expected calibration error with 15 bins. Bold and underline denote the best
and second-best values.}
\label{tab:extended_tn3k}
\footnotesize
\setlength{\tabcolsep}{3pt}
\begin{tabular*}{\linewidth}{@{\extracolsep{\fill}}lccccccc@{}}
\toprule
Method & DSC\,$\uparrow$ & HD95\,$\downarrow$ & ASSD\,$\downarrow$ & SD$_2$\,$\uparrow$
& BF$_2$\,$\uparrow$ & Brier\,$\downarrow$ & ECE$_{15}^{\mathrm{global}}$\,$\downarrow$ \\
\midrule
MK-UNet~\citep{mkunet}                       & 0.8060 & 12.35 [5.39--30.50] & 3.54 [1.82--7.40] & 0.5129 & 0.5131 & 0.0266 & 0.0183 \\
\nameYOLO{}~\citep{yoloseg2026}              & 0.8209 & 12.01 [5.00--35.65] & 3.20 [1.76--7.31] & 0.5402 & 0.5405 & 0.0236 & \underline{0.0152} \\
FusionU-Net~\citep{li2024fusionunet}         & 0.8283 & 10.47 [4.12--28.70] & 3.05 [1.63--6.77] & 0.5566 & 0.5567 & 0.0245 & 0.0182 \\
nnWNet~\citep{nnwnet}                        & 0.8296 & 8.16 [4.07--23.31]  & 2.76 [1.63--6.16] & 0.5455 & 0.5457 & 0.0240 & 0.0194 \\
\nameMamba{}~\citep{wang2024mambaunet}       & 0.8379 & 8.54 [4.64--21.46]  & 2.77 [1.69--5.74] & 0.5395 & 0.5396 & 0.0221 & 0.0191 \\
MSDUNet~\citep{msdunet}                      & 0.8251 & 10.17 [4.47--26.92] & 2.98 [1.69--6.17] & 0.5414 & 0.5415 & 0.0236 & 0.0160 \\
MDPNet~\citep{mdpnet}                        & 0.8241 & 9.43 [4.47--26.83]  & 3.00 [1.73--6.51] & 0.5280 & 0.5282 & 0.0248 & 0.0199 \\
\nameTransAtt{}~\citep{chen2023transattunet} & 0.8375 & 9.00 [4.24--27.08]  & 2.81 [1.61--5.99] & 0.5570 & 0.5571 & 0.0225 & 0.0172 \\
EMCAD~\citep{rahman2024emcad}                & \underline{0.8507} & 6.77 [3.64--16.46] & \underline{2.34} [1.40--4.83] & \underline{0.5744} & \underline{0.5745} & 0.0236 & 0.0210 \\
\nameSwin{}~\citep{cao2022swinunet}          & 0.8289 & 8.23 [4.35--24.94]  & 2.82 [1.68--6.16] & 0.5385 & 0.5387 & 0.0238 & 0.0203 \\
PraNet~\citep{fan2020pranet}                 & 0.8474 & \underline{6.74} [3.61--17.90] & 2.43 [1.48--4.94] & 0.5688 & 0.5688 & \rev{\underline{0.0219}} & 0.0200 \\
CFCM-Net~\citep{cfcmnet}                     & 0.8288 & 9.00 [4.30--26.23]  & 2.86 [1.69--6.49] & 0.5288 & 0.5290 & 0.0236 & 0.0174 \\
TransUNet~\citep{chen2021transunet}          & 0.8451 & 7.29 [4.07--20.48]  & 2.61 [1.57--5.34] & 0.5594 & 0.5594 & 0.0238 & 0.0215 \\
\midrule
\textbf{BiSF-Net (ours)}                     & \textbf{0.8659} & \textbf{6.32} [3.99--16.75] & \textbf{2.30} [1.46--4.62] & \textbf{0.5971} & \textbf{0.5972} & \textbf{0.0171} & \textbf{0.0040} \\
\bottomrule
\end{tabular*}
\end{table}

\begin{table}[pos=!htbp]
\centering
\caption{TN3K-to-DDTI transfer~\citep{gong2021tn3k,pedraza2015ddti},
averaged across seeds 42, 43 and 44. Zero-shot applies the TN3K-trained
model directly; few-shot adapts it with labels from 20\% of the DDTI
development partition. DSC is the image-wise mean\,$\pm$\,population
standard deviation; HD95 and ASSD are median [interquartile range] in
pixels. Bold and underline denote the best and second-best values.}
\label{tab:transfer}
\scriptsize
\setlength{\tabcolsep}{2pt}
\begin{tabular*}{\linewidth}{@{\extracolsep{\fill}}lccccccc@{}}
\toprule
& & \multicolumn{3}{c}{Zero-shot} & \multicolumn{3}{c}{Few-shot} \\
\cmidrule(lr){3-5}\cmidrule(l){6-8}
Method & Params (M)\,$\downarrow$ & DSC\,$\uparrow$ & HD95\,$\downarrow$ & ASSD\,$\downarrow$
& DSC\,$\uparrow$ & HD95\,$\downarrow$ & ASSD\,$\downarrow$ \\
\midrule
\nameMamba{}~\citep{wang2024mambaunet} & 19.12 & \underline{0.6323}\sd{0.31} & \underline{28.10} [11.18--54.72] & \underline{8.45} [3.56--17.31] & \underline{0.7886}\sd{0.21} & \underline{12.06} [7.07--24.63] & \underline{3.93} [2.42--7.22] \\
FusionU-Net~\citep{li2024fusionunet}   & 5.50  & 0.4993\sd{0.36} & 43.87 [17.02--70.61] & 12.19 [4.90--26.06] & 0.7831\sd{0.19} & 17.76 [7.30--33.86] & 4.78 [2.51--8.66] \\
MSDUNet~\citep{msdunet}                & 22.17 & 0.4842\sd{0.35} & 50.49 [22.57--77.55] & 16.56 [6.66--31.14] & 0.7803\sd{0.20} & 13.98 [7.25--29.04] & 4.33 [2.65--8.69] \\
MK-UNet~\citep{mkunet}                 & \textbf{0.32} & 0.4716\sd{0.34} & 44.51 [21.79--70.15] & 14.57 [6.40--26.03] & 0.7559\sd{0.21} & 16.55 [7.92--32.26] & 5.24 [2.74--9.26] \\
nnWNet~\citep{nnwnet}                  & 7.04  & 0.3879\sd{0.38} & 57.93 [26.00--120.85] & 20.75 [8.31--63.03] & 0.7755\sd{0.22} & 13.89 [6.77--30.66] & 4.21 [2.30--9.06] \\
\midrule
\textbf{BiSF-Net (ours)}               & \underline{4.98} & \textbf{0.6595}\sd{0.30} & \textbf{26.40} [9.90--54.77] & \textbf{8.42} [3.50--18.09] & \textbf{0.7978}\sd{0.18} & \textbf{11.18} [6.49--26.95] & \textbf{3.76} [2.31--7.79] \\
\bottomrule
\end{tabular*}
\end{table}

\subsection{Zero-shot and few-shot cross-dataset transfer}
\label{sec:transfer}
Table~\ref{tab:transfer} evaluates TN3K-to-DDTI transfer before and after
limited-label adaptation. BiSF-Net leads the zero-shot comparison and remains
the strongest model after limited-label adaptation, with favorable overlap and
boundary-distance behavior in both settings. This consistent ordering suggests
that BSF learns cross-scale structural relationships that remain useful when
image appearance changes between datasets. The MSR decoder can then reuse
these relationships through attention-guided processing at multiple receptive
fields. The additional benefit after adaptation indicates that the transferred
representation can be aligned efficiently to the target-domain appearance
without losing the contour information learned from the source dataset.

\begin{table}[pos=!htbp]
\centering
\caption{TN3K synthetic-corruption results~\citep{gong2021tn3k}, averaged
across seeds 42, 43 and 44. DSC is the image-wise mean\,$\pm$\,population
standard deviation. Drop compares clean DSC with the three-condition mean.
\rev{The seven comparators with the smallest Drop are shown, ordered by Drop.}
Bold and underline denote the best and second-best values.}
\label{tab:robustness}
\footnotesize
\begin{tabular*}{\linewidth}{@{\extracolsep{\fill}}lccccc@{}}
\toprule
Method & Clean\,$\uparrow$ & Speckle\,$\uparrow$ & Blur\,$\uparrow$ & Contrast\,$\uparrow$ & Drop\,$\downarrow$ \\
\midrule
TransUNet~\citep{chen2021transunet}          & 0.845\sd{0.17} & \underline{0.813}\sd{0.20} & \underline{0.794}\sd{0.21} & \textbf{0.844}\sd{0.17} & \textbf{0.028} \\
EMCAD~\citep{rahman2024emcad}                & \underline{0.851}\sd{0.17} & 0.811\sd{0.21} & 0.779\sd{0.24} & 0.831\sd{0.21} & 0.044 \\
MSDUNet~\citep{msdunet}                      & 0.825\sd{0.19} & 0.800\sd{0.21} & 0.749\sd{0.25} & 0.742\sd{0.26} & 0.062 \\
\nameMamba{}~\citep{wang2024mambaunet}       & 0.838\sd{0.18} & 0.762\sd{0.24} & 0.697\sd{0.29} & 0.808\sd{0.22} & 0.082 \\
CFCM-Net~\citep{cfcmnet}                     & 0.829\sd{0.19} & 0.730\sd{0.28} & 0.696\sd{0.30} & 0.773\sd{0.25} & 0.095 \\
\nameSwin{}~\citep{cao2022swinunet}          & 0.829\sd{0.19} & 0.761\sd{0.25} & 0.660\sd{0.31} & 0.754\sd{0.26} & 0.104 \\
\nameTransAtt{}~\citep{chen2023transattunet} & 0.838\sd{0.19} & 0.578\sd{0.32} & 0.704\sd{0.28} & 0.747\sd{0.27} & 0.161 \\
\midrule
\textbf{BiSF-Net (ours)}                     & \textbf{0.866}\sd{0.14} & \textbf{0.840}\sd{0.18} & \textbf{0.816}\sd{0.20} & \underline{0.843}\sd{0.18} & \underline{0.033} \\
\bottomrule
\end{tabular*}
\end{table}

\subsection{Synthetic corruption stress tests}
\label{sec:robustness}
Fixed checkpoints were evaluated on matched clean and synthetically degraded
TN3K images (Table~\ref{tab:robustness}). BiSF-Net provides the strongest
absolute segmentation quality under speckle and blur and remains competitive
under contrast reduction, with a modest average decline from clean performance.
\rev{Among the seven comparators with the smallest decline, only TransUNet
records a lower Drop (0.028 versus 0.033), yet its DSC remains below that of
BiSF-Net on clean, speckled and blurred images.}
This behavior reflects the complementary roles of degradation augmentation,
which exposes relevant appearance variations; the parallel receptive fields
and attention mechanisms in MSR, which reduce reliance on a single texture
scale and suppress irrelevant responses; and BSF, whose exchanged coarse
context helps preserve lesion structure when fine cues are corrupted.

\begin{figure}[pos=!htbp]
\centering
\setlength{\tabcolsep}{1.5pt}
\renewcommand{\arraystretch}{0.5}
\newcommand{\robustimgwidth}{0.174\linewidth}

\begin{tabular}{@{}cccc@{}}
{\footnotesize Clean} &
{\footnotesize Speckle} &
{\footnotesize Blur} &
{\footnotesize Contrast} \\

\includegraphics[width=\robustimgwidth]{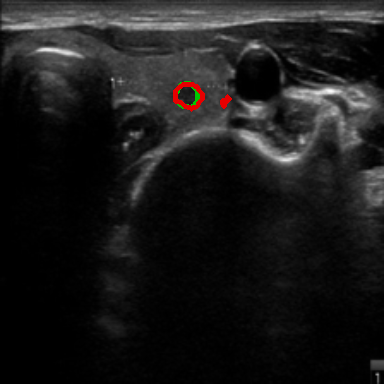} &
\includegraphics[width=\robustimgwidth]{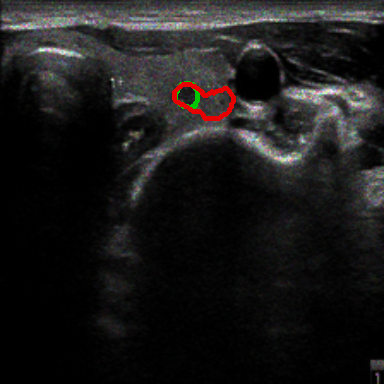} &
\includegraphics[width=\robustimgwidth]{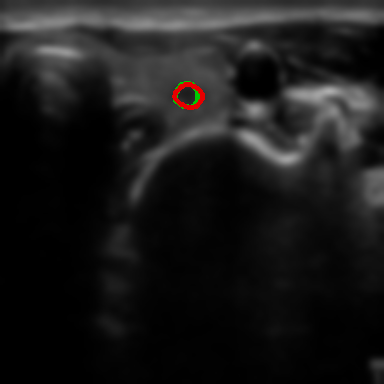} &
\includegraphics[width=\robustimgwidth]{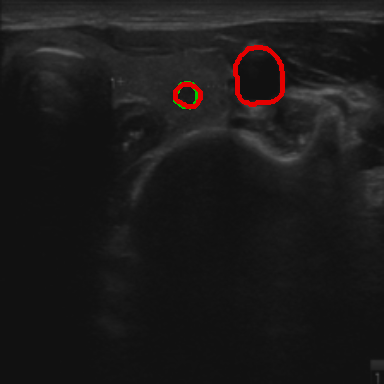} \\

\includegraphics[width=\robustimgwidth]{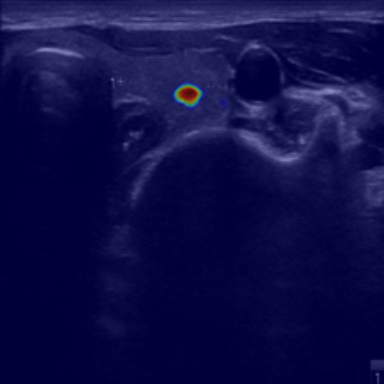} &
\includegraphics[width=\robustimgwidth]{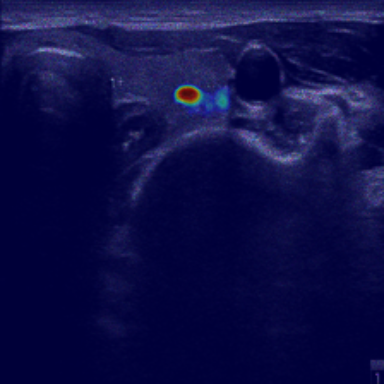} &
\includegraphics[width=\robustimgwidth]{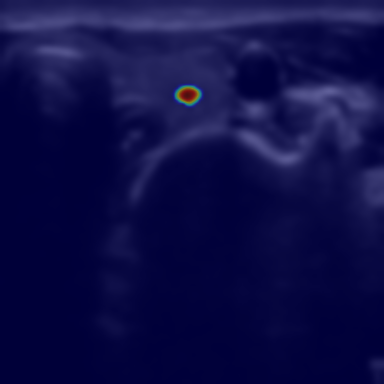} &
\includegraphics[width=\robustimgwidth]{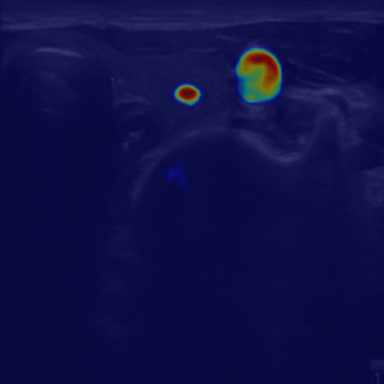} \\[3pt]

\includegraphics[width=\robustimgwidth]{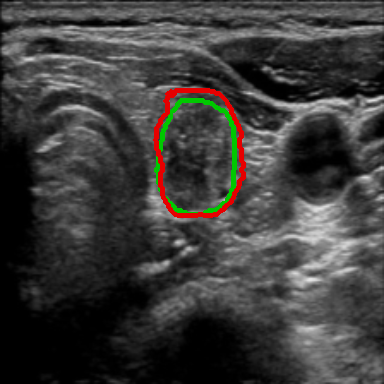} &
\includegraphics[width=\robustimgwidth]{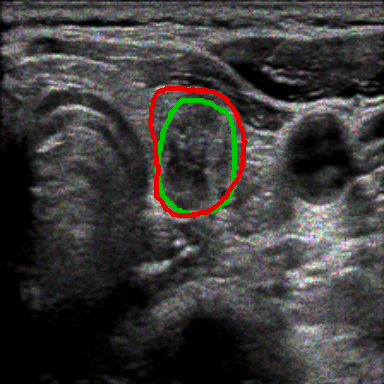} &
\includegraphics[width=\robustimgwidth]{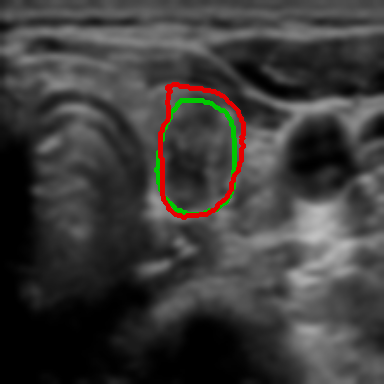} &
\includegraphics[width=\robustimgwidth]{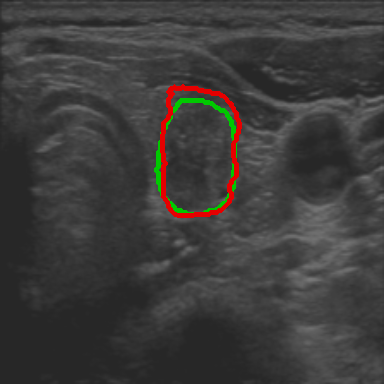} \\

\includegraphics[width=\robustimgwidth]{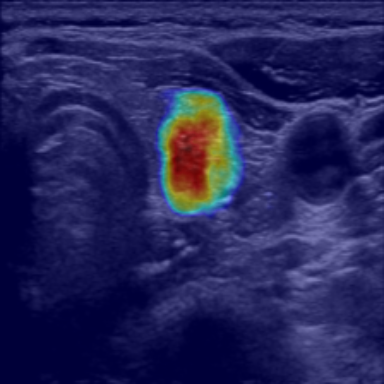} &
\includegraphics[width=\robustimgwidth]{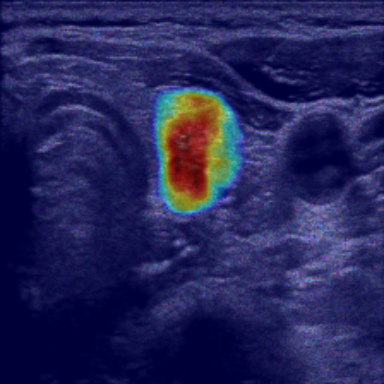} &
\includegraphics[width=\robustimgwidth]{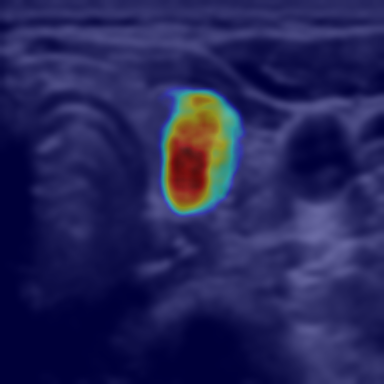} &
\includegraphics[width=\robustimgwidth]{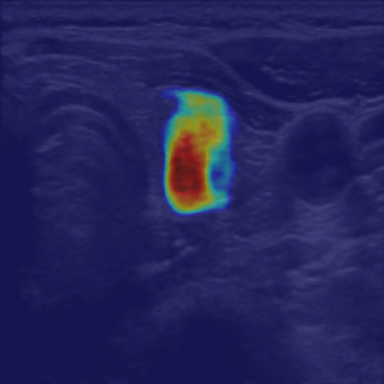} \\[3pt]

\includegraphics[width=\robustimgwidth]{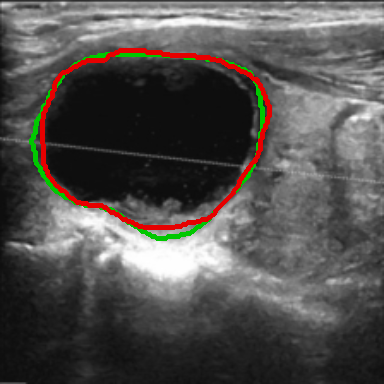} &
\includegraphics[width=\robustimgwidth]{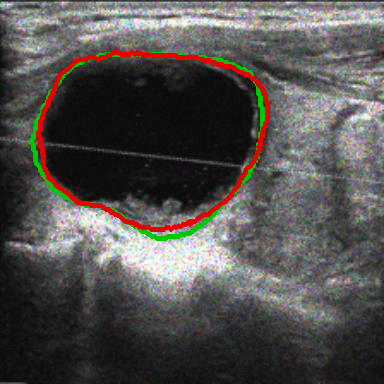} &
\includegraphics[width=\robustimgwidth]{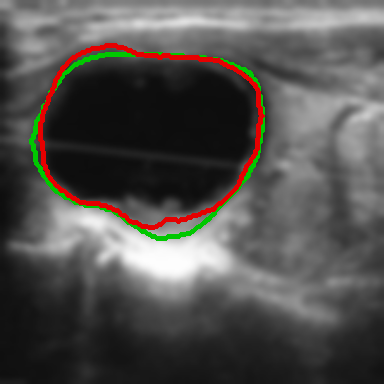} &
\includegraphics[width=\robustimgwidth]{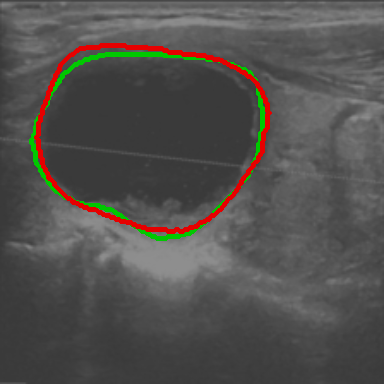} \\

\includegraphics[width=\robustimgwidth]{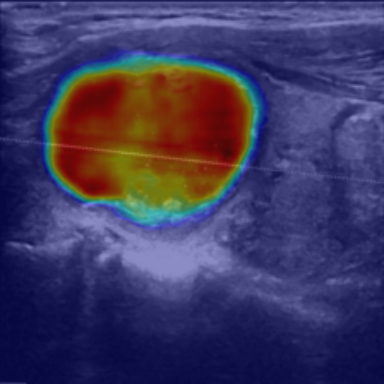} &
\includegraphics[width=\robustimgwidth]{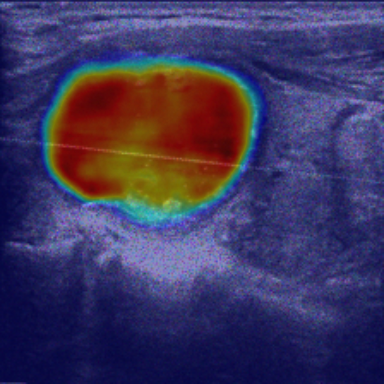} &
\includegraphics[width=\robustimgwidth]{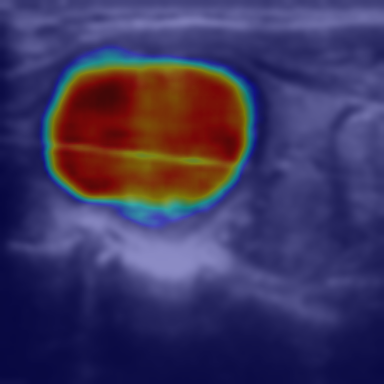} &
\includegraphics[width=\robustimgwidth]{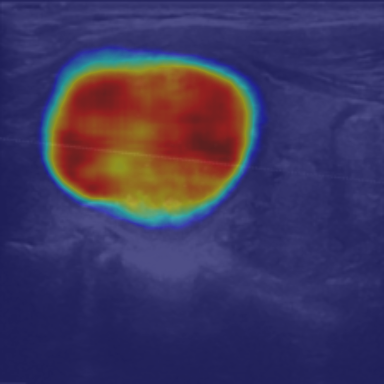} \\[3pt]
\end{tabular}

\caption{Illustrative BiSF-Net predictions and Grad-CAM sensitivity maps
under synthetic degradation. For each selected
TN3K~\citep{gong2021tn3k} case, the
first row of a pair shows the input with reference (green) and prediction
(red) contours; the second shows the independently normalized sensitivity
map. Columns correspond to clean, speckle, blur, and contrast conditions.}
\label{fig:robust_vis}
\end{figure}

Figure~\ref{fig:robust_vis} shows representative predictions and activation
maps under the three degradations. Detailed visual interpretation is provided
in Supplementary Section~S4.

\subsection{Qualitative results}
\label{sec:qualitative}
\begin{figure}[pos=!htbp]
\centering
\setlength{\tabcolsep}{1.2pt}\renewcommand{\arraystretch}{0.40}
\newcommand{\pw}{0.135\textwidth}
\begin{tabular}{cccccc}
{\footnotesize Input image} & {\footnotesize EMCAD} & {\footnotesize TransUNet} & {\footnotesize FusionU-Net} & {\footnotesize nnWNet} & {\footnotesize \textbf{BiSF-Net (ours)}} \\
\includegraphics[width=\pw]{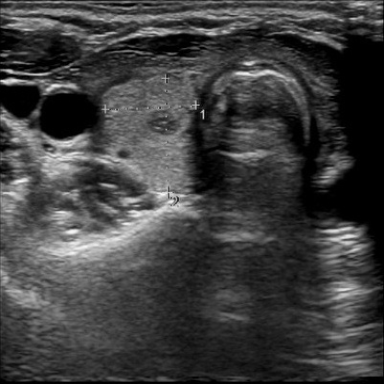} & \includegraphics[width=\pw]{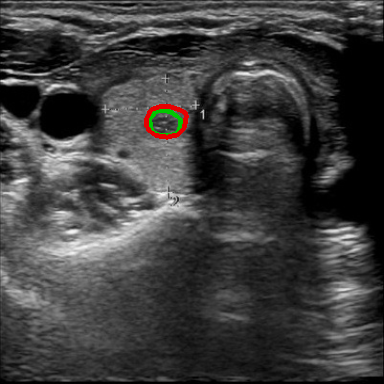} & \includegraphics[width=\pw]{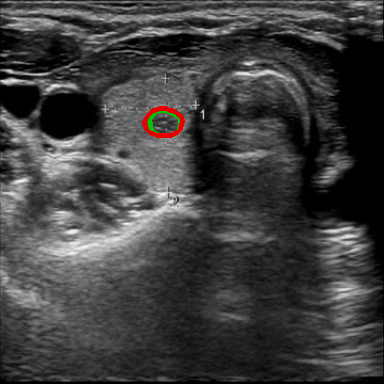} & \includegraphics[width=\pw]{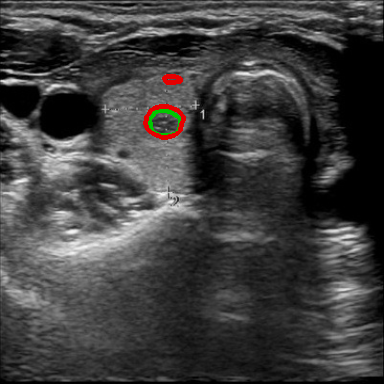} & \includegraphics[width=\pw]{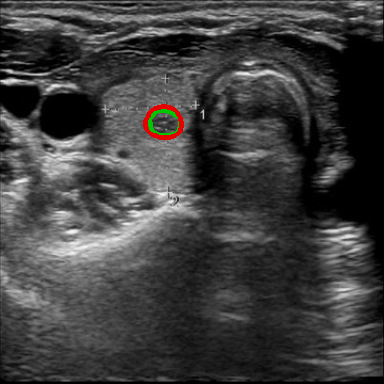} & \includegraphics[width=\pw]{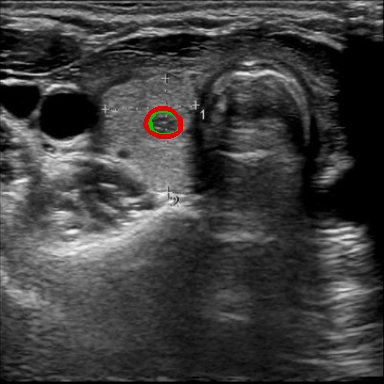} \\
\includegraphics[width=\pw]{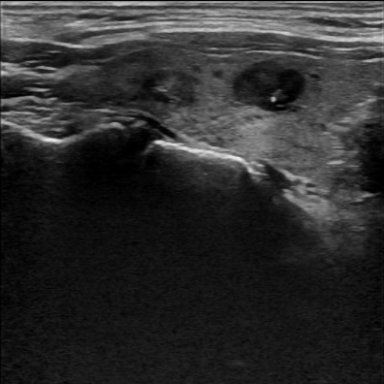} & \includegraphics[width=\pw]{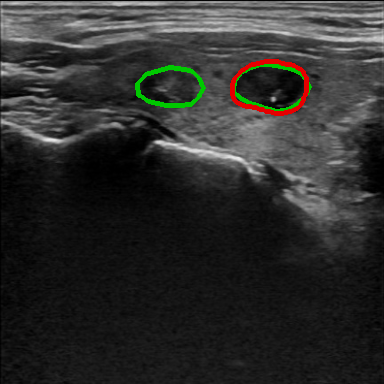} & \includegraphics[width=\pw]{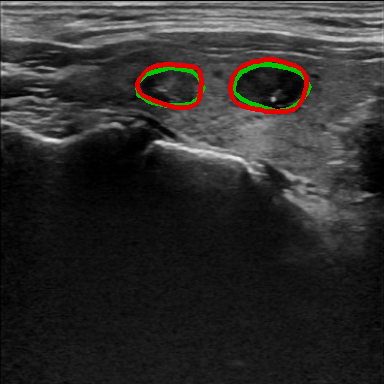} & \includegraphics[width=\pw]{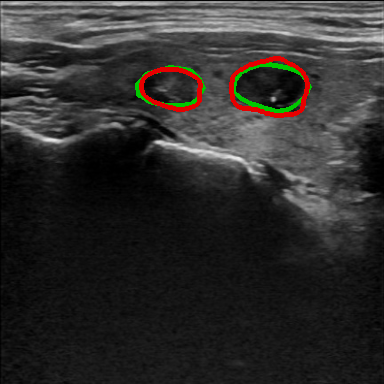} & \includegraphics[width=\pw]{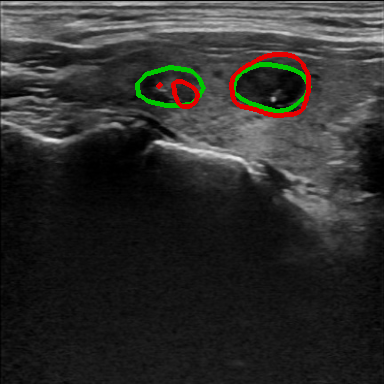} & \includegraphics[width=\pw]{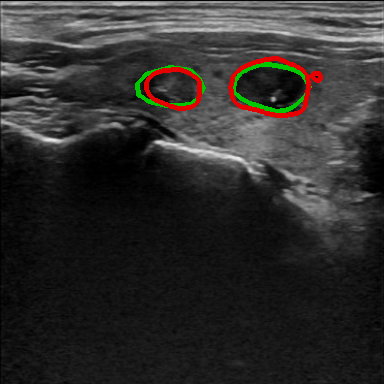} \\
\includegraphics[width=\pw]{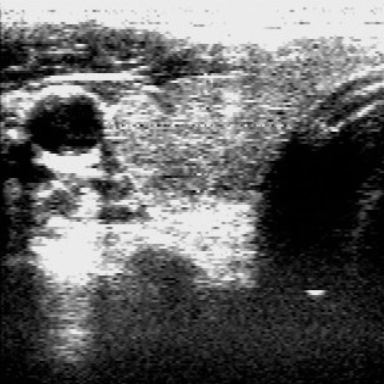} & \includegraphics[width=\pw]{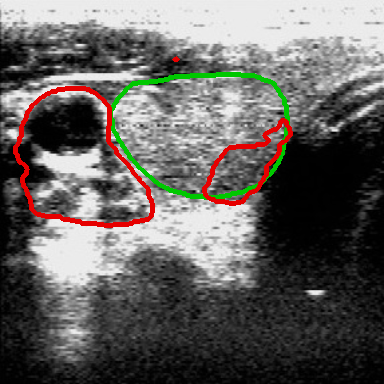} & \includegraphics[width=\pw]{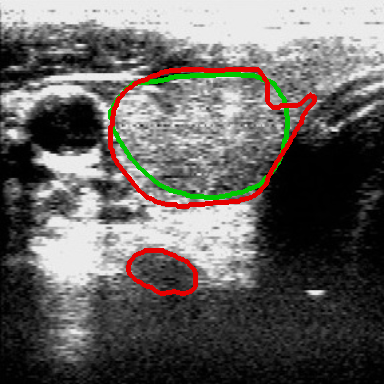} & \includegraphics[width=\pw]{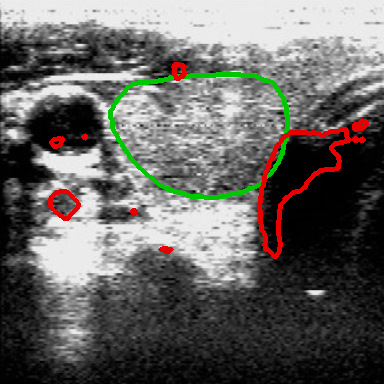} & \includegraphics[width=\pw]{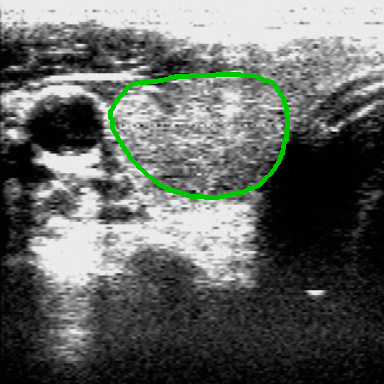} & \includegraphics[width=\pw]{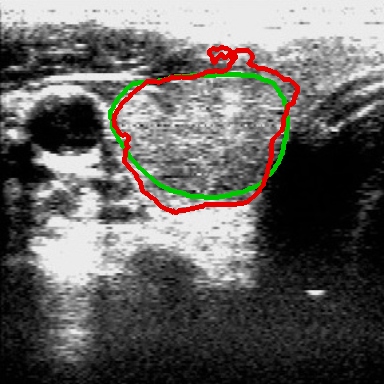} \\
\end{tabular}
\caption{Illustrations of selected challenging
TN3K~\citep{gong2021tn3k} cases under
the primary reporting protocol, spanning nodule size and boundary clarity.
Columns show the input followed by EMCAD, TransUNet, FusionU-Net, nnWNet, and
BiSF-Net. Green denotes the reference contour and red denotes the prediction.}
\label{fig:qualitative}
\end{figure}

\begin{figure}[pos=!htbp]
\centering
\setlength{\tabcolsep}{1.2pt}\renewcommand{\arraystretch}{0.40}
\newcommand{\pw}{0.135\textwidth}
\begin{tabular}{cccccc}
{\footnotesize Input image} & {\footnotesize EMCAD} & {\footnotesize TransUNet} & {\footnotesize FusionU-Net} & {\footnotesize nnWNet} & {\footnotesize \textbf{BiSF-Net (ours)}} \\
\includegraphics[width=\pw]{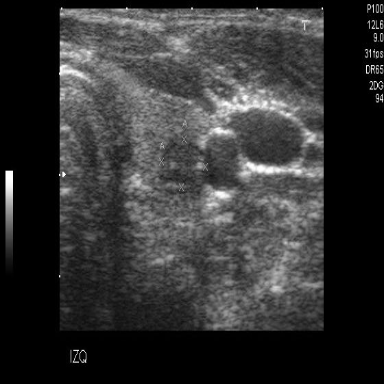} & \includegraphics[width=\pw]{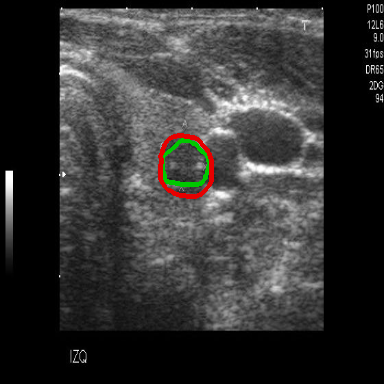} & \includegraphics[width=\pw]{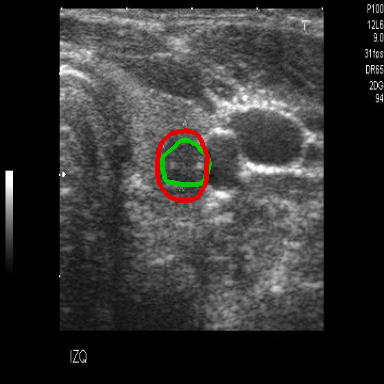} & \includegraphics[width=\pw]{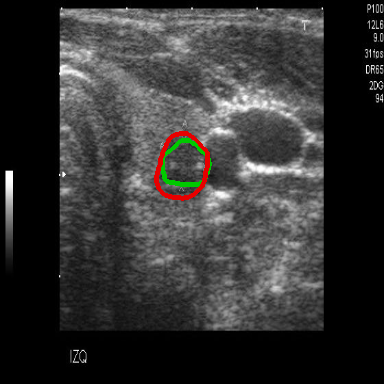} & \includegraphics[width=\pw]{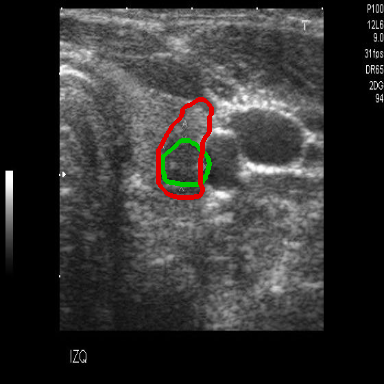} & \includegraphics[width=\pw]{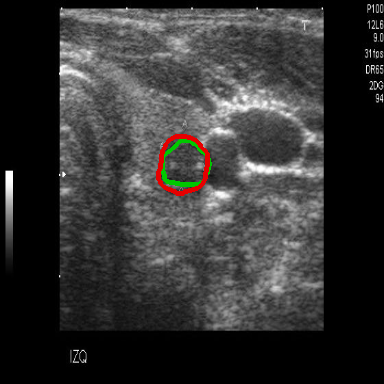} \\
\includegraphics[width=\pw]{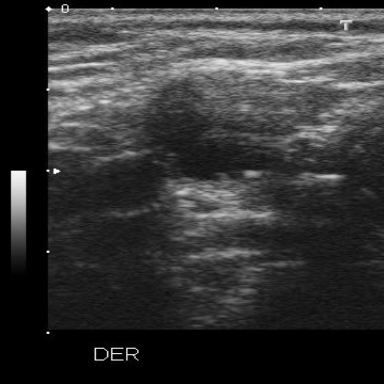} & \includegraphics[width=\pw]{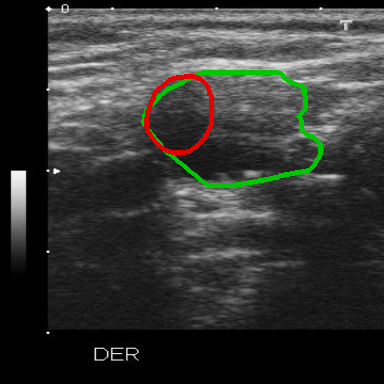} & \includegraphics[width=\pw]{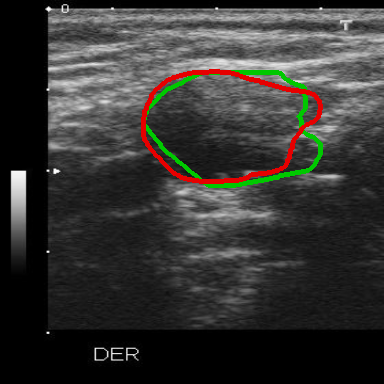} & \includegraphics[width=\pw]{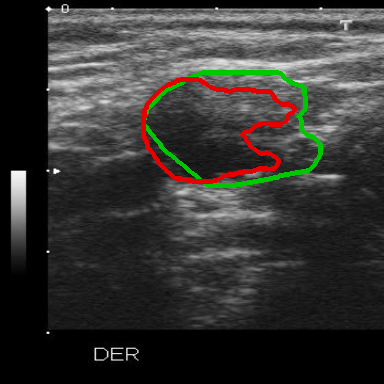} & \includegraphics[width=\pw]{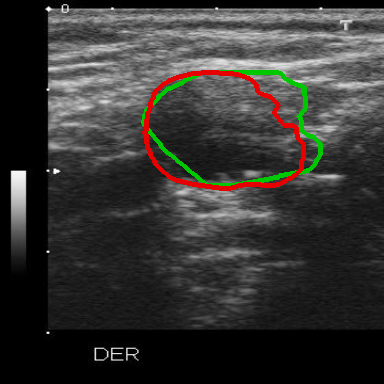} & \includegraphics[width=\pw]{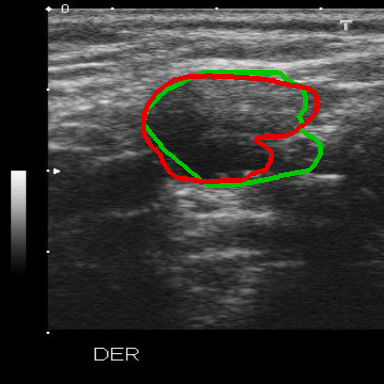} \\
\includegraphics[width=\pw]{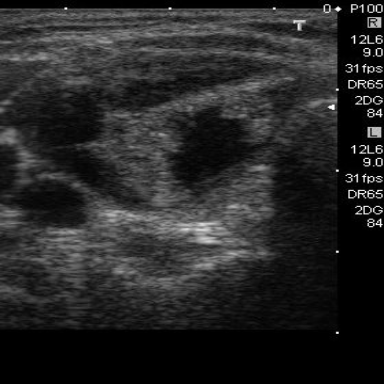} & \includegraphics[width=\pw]{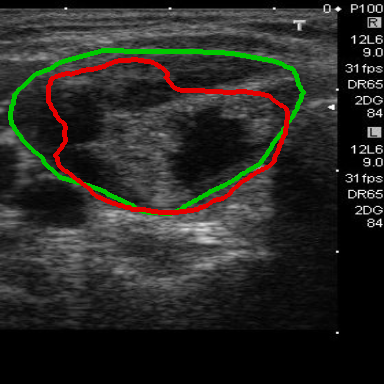} & \includegraphics[width=\pw]{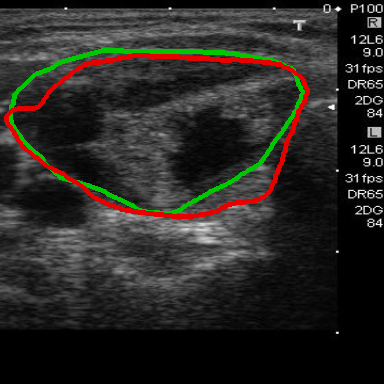} & \includegraphics[width=\pw]{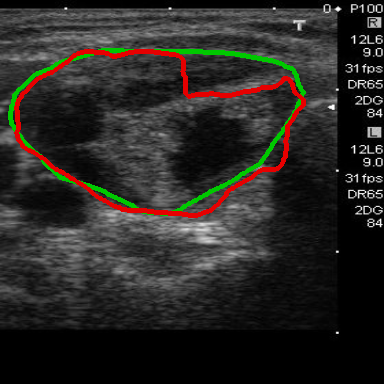} & \includegraphics[width=\pw]{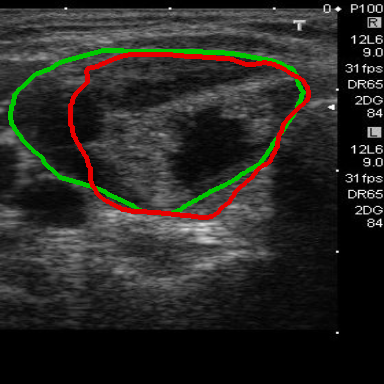} & \includegraphics[width=\pw]{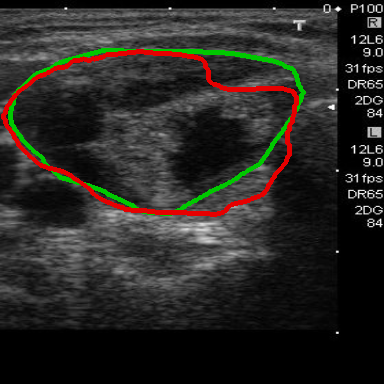} \\
\end{tabular}
\caption{Illustrations of selected challenging
DDTI~\citep{pedraza2015ddti} cases under
the primary reporting protocol.
Columns and contour colors follow
Figure~\ref{fig:qualitative}.}
\label{fig:qualitative_ddti}
\end{figure}

Figures~\ref{fig:qualitative} and~\ref{fig:qualitative_ddti} compare contours on
representative TN3K and DDTI cases spanning different nodule sizes, contrast,
and boundary clarity. BiSF-Net closely follows the reference boundaries and
maintains contour continuity in the displayed examples, including small,
multifocal, weak-margin, and heterogeneous nodules. The comparison also shows
fewer detached foreground regions in the selected difficult cases.
Supplementary Section~S4 provides the extended case-wise interpretation.

\subsection{Attention analysis}
\label{sec:attention}
\begin{figure}[pos=!htbp]
\centering
\setlength{\tabcolsep}{1.5pt}\renewcommand{\arraystretch}{0.40}
\newcommand{\pw}{0.155\textwidth}
\begin{tabular}{cccccc}
{\footnotesize Input image + GT} & {\footnotesize EMCAD} & {\footnotesize TransUNet} & {\footnotesize FusionU-Net} & {\footnotesize nnWNet} & {\footnotesize \textbf{BiSF-Net (ours)}} \\
\includegraphics[width=\pw]{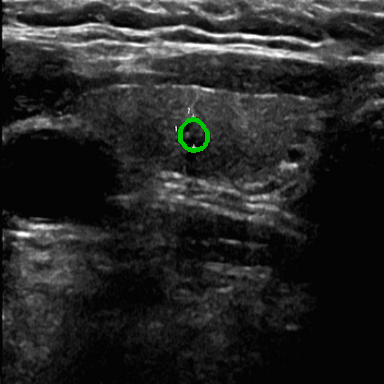} & \includegraphics[width=\pw]{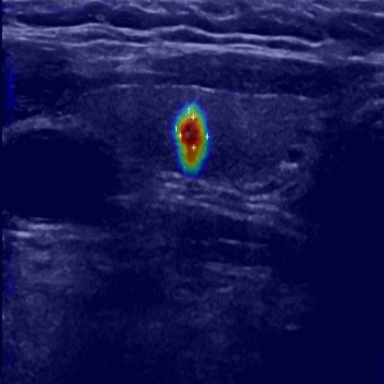} & \includegraphics[width=\pw]{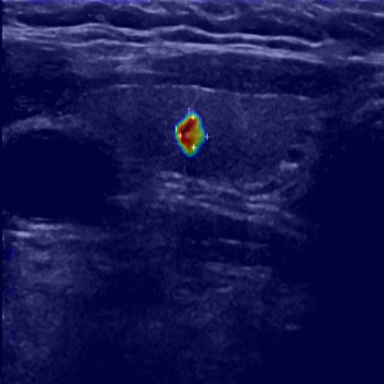} & \includegraphics[width=\pw]{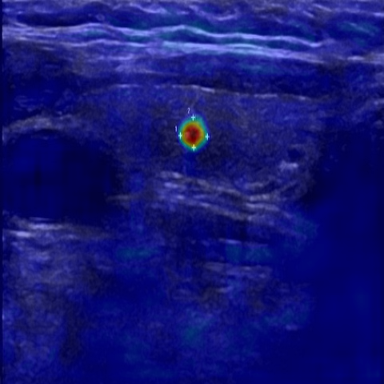} & \includegraphics[width=\pw]{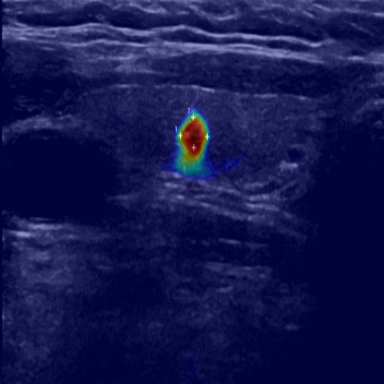} & \includegraphics[width=\pw]{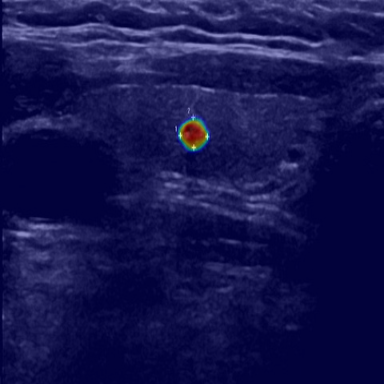} \\
\includegraphics[width=\pw]{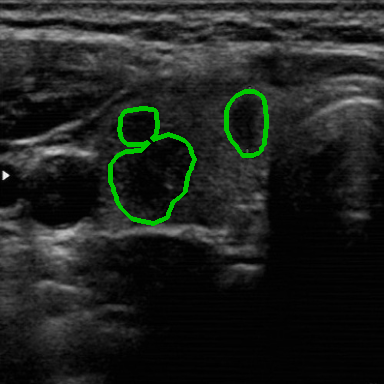} & \includegraphics[width=\pw]{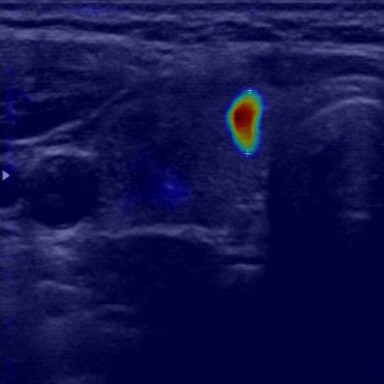} & \includegraphics[width=\pw]{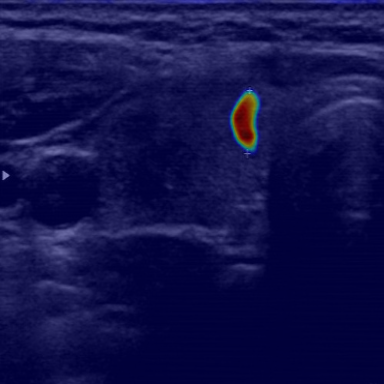} & \includegraphics[width=\pw]{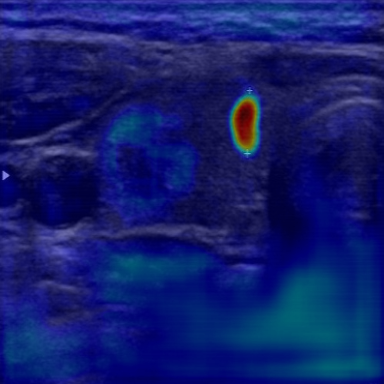} & \includegraphics[width=\pw]{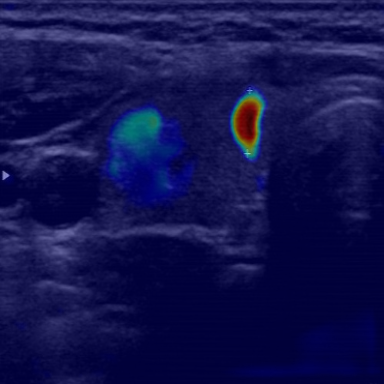} & \includegraphics[width=\pw]{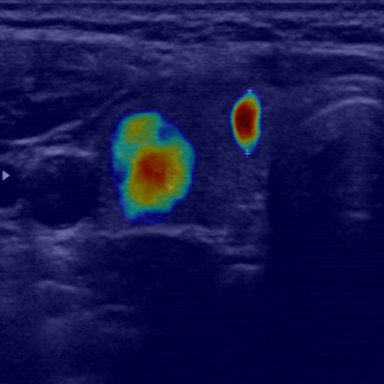} \\
\includegraphics[width=\pw]{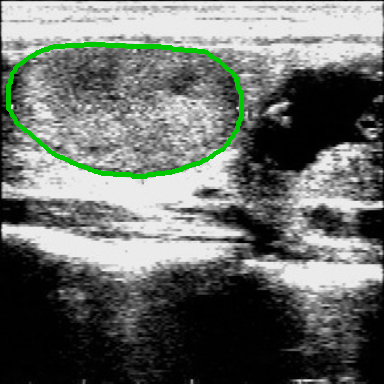} & \includegraphics[width=\pw]{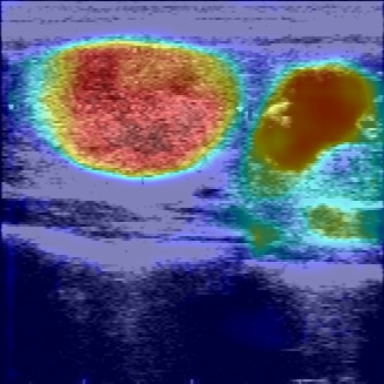} & \includegraphics[width=\pw]{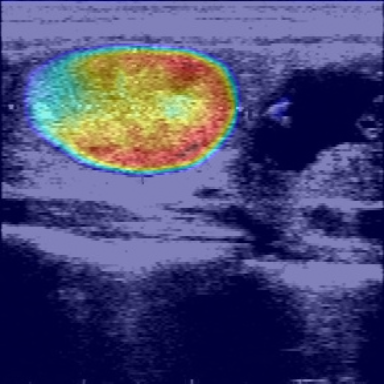} & \includegraphics[width=\pw]{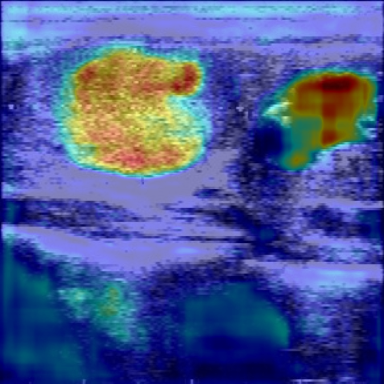} & \includegraphics[width=\pw]{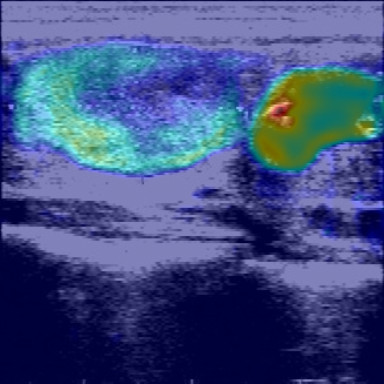} & \includegraphics[width=\pw]{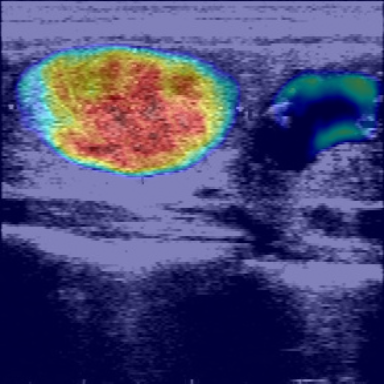} \\
\end{tabular}
\caption{Grad-CAM sensitivity maps for the
selected TN3K~\citep{gong2021tn3k} cases in
Figure~\ref{fig:qualitative}.
The first column shows the input and reference contour; the remaining columns
show independently normalized maps for EMCAD, TransUNet, FusionU-Net, nnWNet, and
BiSF-Net. Warmer colors indicate greater local sensitivity within each model.}
\label{fig:gradcam}
\end{figure}

Figure~\ref{fig:gradcam} presents Grad-CAM
visualizations~\citep{selvaraju2017gradcam} for representative TN3K cases.
BiSF-Net produces compact responses aligned with the annotated nodules in the
displayed examples, whereas several comparator maps extend more broadly into
surrounding tissue. This visual evidence is consistent with the contour
selectivity reported by the boundary metrics. The extended comparison is given
in Supplementary Section~S4.

\FloatBarrier
\section{Discussion}
\label{sec:discussion}
The common-protocol results show a consistent overall advantage for BiSF-Net.
Leading overlap on both TN3K and DDTI is accompanied by near-leading precision
and recall, indicating balanced lesion coverage and foreground selectivity.
Table~\ref{tab:extended_tn3k} strengthens this interpretation because improved
surface agreement and boundary distance coincide with lower probability
errors. The framework therefore improves contour localization and confidence
quality in addition to regional overlap.

The cumulative construction study clarifies how the two principal modules
contribute to this outcome. BSF provides the largest architectural improvement
because its two-round pathway permits fine-to-coarse contextual exchange and
coarse-to-fine spatial refinement before decoding. This reconciliation adds
computational complexity through cross-scale projections and refinement nodes.
By contrast, introducing the MKR core modestly improves segmentation while
reducing the parameter burden: parallel depthwise branches enlarge
receptive-field diversity more economically than dense full-channel processing.
Channel and spatial attention are integral to the complete MSR block and
selectively emphasize lesion-relevant channels and locations before those
branches operate. Thus, BSF supplies the strongest performance gain, whereas
MSR improves feature reconstruction while recovering parameter efficiency.
Stage-wise supervision, scale replay, and degradation augmentation reinforce
these architectural roles through complementary optimization signals rather
than acting as isolated additions.

Figure~\ref{fig:efficiency} shows that this allocation of capacity places
BiSF-Net favorably in both the Dice--parameter and Dice--computation planes.
The framework uses substantially fewer parameters than the strongest
high-capacity comparators because multi-scale processing is concentrated in
the skip pathway and decoder instead of being assigned to a large global
encoder. The verified cross-paper values in Table~\ref{tab:sota-published}
provide complementary context for the TN3K result and preserve the same overall
ranking. Together, the controlled and reported-value comparisons indicate that
bidirectional skip reconciliation and attention-guided MSR decoding provide a
favorable accuracy--resource allocation across distinct architecture families.

The transfer and degradation results provide complementary evidence about the
learned representation. The cross-dataset behavior suggests that bidirectional
skip exchange captures structural relationships across scales that remain
useful when texture and contrast change. Limited-label adaptation can then
align these features with the target image distribution. Under degradation,
the combination of multi-receptive-field processing, attention-guided feature
selection, and noise-aware augmentation helps preserve lesion structure when
local appearance cues become unreliable. This behavior is relevant to
ultrasound because acquisition settings, operator technique, and lesion
echogenicity can all alter local contrast and texture.

The qualitative contours and activation maps provide an image-level view of
these aggregate findings. Continuous contours on small and weak-margin nodules
are consistent with the boundary results, while compact lesion-centered
responses are consistent with the precision and calibration behavior. In a
clinical image-analysis workflow, more stable contours can support repeatable
nodule-size measurement, reduce the amount of manual boundary correction, and
provide a more reliable region of interest for subsequent computer-assisted
assessment. The combined evidence therefore supports BiSF-Net as an accurate
and computationally efficient framework for thyroid-nodule delineation in
B-mode ultrasound.

\subsection{Scope of the comparison}
The cumulative construction study changes several groups of operations.
For example, the transition to $\mathcal V_4$ introduces both full deep
supervision and multi-scale training. The improvement therefore estimates
their combined contribution in that configuration. Similarly, the
aggregate transfer scores cannot identify which anatomical or acquisition
differences explain the gap between in-domain and zero-shot performance.

\rev{The two Choquet integrals} define two further comparisons. Holding the auxiliary
objective fixed while learning the kernel capacities would isolate decoder
aggregation. Holding the decoder fixed while learning the loss capacity
would isolate supervision. A factorial experiment would also test their
interaction. It would require the same data split, initialization policy,
batch size, checkpoint rule and inference procedure in all four conditions.
The present comparisons establish no incremental gain for either integral.

\section{Conclusion}\label{sec:conclusion}
BiSF-Net combines bidirectional skip refinement and multi-kernel attention
decoding \rev{with Choquet fusion of the kernel branches, and} six-head
supervision \rev{with Choquet loss aggregation, together with} multi-scale
replay and image degradation during training. \rev{It} achieved Dice scores of
0.8659 on TN3K and 0.8368 on DDTI with 4.98 million trainable parameters.
The corresponding IoU scores were 0.7847 and 0.7423.
The decrease in zero-shot performance on DDTI and the recovery after
limited-label adaptation highlight the dependence of segmentation on the
target image distribution. Distances on the resized grid describe contour
agreement in pixels. Their interpretation in physical units would require
image spacing. Further work should \rev{isolate the contribution of each Choquet
integral} under matched
conditions and assess generalization across institutions, scanners and
acquisition protocols.

\section*{\texorpdfstring{\rev{Supplementary material}}{Supplementary material}}
\rev{Supplementary Sections S1--S4, cited in the text, follow the
reference list.}

\section*{Data and code availability}
TN3K is available from the \href{https://github.com/haifangong/TRFE-Net-for-thyroid-nodule-segmentation}{dataset authors}~\cite{gong2021tn3k,gong2023trfe}.
The second dataset is the \href{https://cimalab.unal.edu.co/software/detail/2}{DDTI release}~\cite{pedraza2015ddti}.
The authors plan to release source code and configuration files
through \ifblind a public repository\else
\href{https://github.com/PLASS-Lab/BISF-Net}{the BiSF-Net repository}\fi.

\section*{Ethics statement}
The analysis used public, de-identified ultrasound images. It involved
no participant recruitment, intervention or access to identifiable
private information.

\section*{Declaration of competing interest}
\rev{The authors declare that they have no known competing financial
interests or personal relationships that could have appeared to influence
the work reported in this paper.}

\ifblind\else
\section*{Acknowledgements}
This research was supported by the Ministry of Science and ICT (MSIT),
Republic of Korea, through the Information Technology Research Center (ITRC)
support program (IITP-2026-RS-2020-II201789) and the Artificial Intelligence
Convergence Innovation Human Resources Development program
(IITP-2026-RS-2023-00254592), supervised by the Institute for Information \&
Communications Technology Planning \& Evaluation (IITP). This study was also
supported by the Commercialization Promotion Agency for R\&D Outcomes grant
funded by MSIT (RS-2025-02315174). The funders had no role in the study design,
data collection, analysis, interpretation, manuscript preparation, or decision
to submit the article.
\fi

\section*{\texorpdfstring{Declaration of generative AI and AI-assisted technologies in the \rev{manuscript preparation process}}{Declaration of generative AI and AI-assisted technologies in the manuscript preparation process}}
During the preparation of this work the authors used OpenAI Codex
\rev{and Claude (Anthropic)} in order to assist with drafting and
editing, assembling the \LaTeX{} files\rev{, preparing the submission
files} and checking the reported values against the original manuscript.
After using \rev{these tools}, the authors reviewed and edited the content
as needed and take full responsibility for the content of the
\rev{published article}.

\bibliographystyle{elsarticle-num}
\bibliography{references}

\clearpage
\setcounter{section}{0}
\setcounter{equation}{0}
\setcounter{figure}{0}
\setcounter{table}{0}
\renewcommand{\thesection}{S\arabic{section}}
\renewcommand{\theequation}{S\arabic{equation}}
\renewcommand{\thefigure}{S\arabic{figure}}
\renewcommand{\thetable}{S\arabic{table}}
\renewcommand{\theHsection}{S\arabic{section}}
\renewcommand{\theHequation}{S\arabic{equation}}
\renewcommand{\theHfigure}{S\arabic{figure}}
\renewcommand{\theHtable}{S\arabic{table}}
\begin{center}
{\Large\bfseries Supplementary material}
\end{center}
\vspace{6pt}

\section{\texorpdfstring{Bidirectional skip fusion and \rev{evaluated model}}{Bidirectional skip fusion and evaluated model}}
The feature dimensions and both directions of skip exchange are given in
\rev{Section~\ref{sec:method} and Tables~\ref{tab:encoder} and~\ref{sup:tab:shapes}}.
\rev{Every exchange node of BiSF-Net uses} the fixed 0.75 native and 0.25 transferred
mixing coefficients. \rev{All reported results come from BiSF-Net with
learned Choquet fusion of the decoder branches and learned Choquet
aggregation of the auxiliary losses. Sections S2--S4 describe its training,
checkpoint and evaluation rules.}

\section{Datasets and reproducibility details}
\label{sup:protocol}

\subsection{Dataset preparation}

TN3K was obtained from the authors' public release at
\url{https://github.com/haifangong/TRFE-Net-for-thyroid-nodule-segmentation}.
It contains 3,493 grayscale images from 2,421 patients. The official 2,879-image
development and 614-image test sets were retained; the development set was
divided into 2,303 training and 576 validation images. The DDTI segmentation
release was obtained from \url{https://cimalab.unal.edu.co/software/detail/2}
and contains 637 image--mask pairs. Five image-level folds of 127 or 128 test
images were used, and the pooled out-of-fold predictions cover every image
once. For transfer, a TN3K-trained checkpoint was evaluated directly on the
held-out DDTI transfer test set and then adapted using 20\% of the DDTI
development partition.

Images and masks were resized to $224\times224$ using bilinear and
nearest-neighbor interpolation, respectively. At evaluation, probability maps
were restored to the original image dimensions for overlap measures. Boundary
and calibration measures were computed on the common $224\times224$ grid.

\subsection{Optimization and inference}

Every model was trained independently with seeds 42, 43, and 44. AdamW used an
initial learning rate of $10^{-4}$, weight decay of $10^{-4}$, and batch size
16~\citep{loshchilov2019adamw}. A cosine schedule reduced the learning rate to
$10^{-7}$ over at most 200 epochs. The gradient norm was clipped to 0.5 after
each scale replay, and early stopping monitored validation Dice with patience
15. Architecture widths, \rev{loss settings}, augmentation ranges, and checkpoint
selection were fixed across seeds and folds. The checkpoint with the highest
validation Dice was retained. \rev{For BiSF-Net, the Choquet capacity
parameters used a learning rate of $10^{-3}$ without weight decay, and the
loss capacity was held at its uniform initialization for the first three
epochs (Table~\ref{tab:training}).} Inference used the primary output head and a
fixed foreground threshold of 0.50.

\subsection{Sequential multi-scale replay}

Each mini-batch was replayed at nominal factors
$\mathcal{S}=\{0.75,1.0,1.25\}$. With base side length $H_0=224$, the realized
side length was
\begin{equation}
h_s=32\operatorname{round}\!\left(\frac{sH_0}{32}\right),
\qquad h_s\in\{160,224,288\}.
\end{equation}
Images and masks were resized using bilinear and nearest-neighbor
interpolation. The three replays were performed sequentially, and each replay
completed an AdamW update before the next scale was processed:
\begin{align}
\mathbf{g}_s&=\nabla_{\boldsymbol{\theta}}
\mathcal{L}_{\mathrm{total}}(f_{\boldsymbol{\theta}}(\mathbf{I}^{(s)}),
\mathbf{G}^{(s)}),\notag\\
\boldsymbol{\theta}&\leftarrow\operatorname{AdamWStep}
(\boldsymbol{\theta},\mathbf{g}_s),\quad s\in\mathcal{S}.
\end{align}

\subsection{Geometric and degradation augmentation}

Random horizontal and vertical flips and rotations by multiples of
$90^{\circ}$ were applied jointly to each image and mask. The image was kept
clean with probability $1/2$; otherwise, speckle, Gaussian blur, or contrast
reduction was selected with probability $1/6$ each. Speckle was implemented as
\begin{equation}
\mathbf{I}'=\operatorname{clip}_{[0,1]}
(\mathbf{I}+\mathbf{I}\odot\boldsymbol{\epsilon}),\quad
\epsilon_p\sim\mathcal{N}(0,\sigma^2),\quad
\sigma\sim\mathcal{U}(0.05,0.20).
\end{equation}
Gaussian blur used $k\in\{3,5,7\}$ and
$\sigma_b\sim\mathcal{U}(0.5,2.0)$. Contrast reduction used
\begin{equation}
\mathbf{I}'=\operatorname{clip}_{[0,1]}
(\gamma(\mathbf{I}-\boldsymbol{\mu})+\boldsymbol{\mu}),\quad
\gamma\sim\mathcal{U}(0.4,1.0),
\end{equation}
where $\boldsymbol{\mu}$ is the per-channel spatial mean. A new transformation
and severity were sampled at every call, and the mask remained unchanged for
the image-space degradation operations.

\subsection{Stage-wise supervision and structure-aware objective}

The primary head reads the final decoder feature. Four auxiliary heads read
the decoder stages before skip addition, and a fifth auxiliary head reads the
encoder bottleneck. All auxiliary logits are resized to the input grid and use the same
target; only the primary head is retained for inference. For head $j$, the
boundary-emphasized target weighting is
\begin{equation}
\boldsymbol{\Omega}=1+5\left|
\operatorname{AvgPool}_{31\times31}(\mathbf{G})-\mathbf{G}\right|.
\end{equation}
\rev{Each head loss is}
\begin{equation}
\rev{\ell_j=}
\mathcal{L}_{\mathrm{wBCE}}(\mathbf{Z}_j,\mathbf{G})+
\mathcal{L}_{\mathrm{wIoU}}(\mathbf{Z}_j,\mathbf{G}),
\qquad \rev{j=0,\ldots,5,}
\end{equation}
where $\mathcal{L}_{\mathrm{wBCE}}$ and $\mathcal{L}_{\mathrm{wIoU}}$ denote
weighted binary cross-entropy and weighted soft-IoU, respectively. \rev{The
training objective keeps unit weight on the primary loss and aggregates the
five auxiliary losses with the learned Choquet integral of
Section~\ref{sec:choquet-loss},}
\begin{equation}
\rev{\mathcal{L}_{\mathrm{total}}=\ell_0+5\,\mathcal{C}_{\nu}(\ell_1,\ldots,\ell_5),}
\end{equation}
\rev{which equals $\sum_{j=0}^{5}\ell_j$ at initialization.}

\section{Metric definitions and implementation rules}
\label{sup:metrics}

For image $i$, let $TP_i$, $FP_i$, and $FN_i$ denote foreground pixel counts.
The regional measures are~\citep{taha2015metrics}
\begin{align}
\mathrm{DSC}_i&=\frac{2TP_i+\varepsilon}
{2TP_i+FP_i+FN_i+\varepsilon},\notag\\
\mathrm{IoU}_i&=\frac{TP_i+\varepsilon}
{TP_i+FP_i+FN_i+\varepsilon},\notag\\
\mathrm{Precision}_i&=\frac{TP_i+\varepsilon}
{TP_i+FP_i+\varepsilon},\notag\\
\mathrm{Recall}_i&=\frac{TP_i+\varepsilon}
{TP_i+FN_i+\varepsilon},
\end{align}
with $\varepsilon=10^{-7}$. Both-empty masks receive regional and surface
scores of one and distances of zero. For a one-empty pair, regional and surface
scores follow the equations above, and surface distances receive the diagonal
of the evaluated grid. Every evaluation image is retained.

Let $\partial P_i$ and $\partial G_i$ be predicted and reference boundaries,
and let $d(a,B)=\min_{b\in B}\|a-b\|_2$. Define
$h_q(A,B)=Q_q\{d(a,B):a\in A\}$ and
$a(A,B)=|A|^{-1}\sum_{x\in A}d(x,B)$. Then
\begin{align}
\mathrm{HD95}_i&=\max\{h_{0.95}(\partial P_i,\partial G_i),
h_{0.95}(\partial G_i,\partial P_i)\},\notag\\
\mathrm{ASSD}_i&=\tfrac{1}{2}\{a(\partial P_i,\partial G_i)+
a(\partial G_i,\partial P_i)\}.
\end{align}
For tolerance $\delta=2$ pixels, boundary precision and recall are calculated
from the proportion of boundary points whose nearest point on the opposite
boundary is within $\delta$. Their harmonic mean gives boundary F1, and the
matched points on both boundaries divided by the total number of boundary
points gives surface Dice.

For foreground probability $p_j$ and label $y_j$ over $N$ pixels, the Brier
score is $N^{-1}\sum_j(p_j-y_j)^2$. Expected calibration error (ECE) uses 15
equal-width bins and is
\begin{equation}
\mathrm{ECE}=\sum_{b=1}^{15}\frac{|B_b|}{N}
|\operatorname{acc}(B_b)-\operatorname{conf}(B_b)|.
\end{equation}
The Brier score and ECE follow established probability-calibration
practice~\citep{guo2017calibration}. Tables report image-wise means, except that HD95
and ASSD use median and interquartile range. DSC is accompanied by the
image-wise population standard deviation on the 0--1 scale.

\section{Extended result interpretation}
\label{sup:interpretation}

\subsection{Common-protocol comparison}

The reproduced models represent complementary segmentation principles.
EMCAD combines a hierarchical encoder with multi-scale depthwise-convolutional
attention decoding~\citep{rahman2024emcad}. PraNet uses coarse localization and
reverse-attention refinement~\citep{fan2020pranet}. TransUNet couples
convolutional locality with long-range token
interaction~\citep{chen2021transunet}. The comparison therefore
covers compact convolutional designs, specialized multi-scale systems,
transformers, state-space models, and \rev{high-capacity networks such as
TransUNet and CFCM-Net}.

BiSF-Net leads the TN3K comparison in DSC, IoU, and recall and ranks second in
precision. Its parameter profile places it near compact convolutional models
and well below the leading high-capacity comparators. On DDTI, the same model
leads DSC and IoU and ranks second in both precision and recall. The agreement
across datasets supports the framework's balance between lesion coverage and
foreground selectivity.

\subsection{Boundary and calibration behavior}

The surface measures complement the overlap results by assessing the location
of the predicted contour. BiSF-Net achieves the shortest HD95 and ASSD and the
highest surface Dice and boundary F1 on TN3K. The Brier score and 15-bin ECE are
also the lowest among the compared models. In the reliability diagrams, its
curve follows the ideal diagonal closely through the populated probability
range on TN3K and maintains favorable aggregate calibration on DDTI. These
patterns show that the overlap gain is accompanied by improved contour
agreement and probability quality.

\begin{figure}[pos=!htbp]
\centering
\includegraphics[width=0.90\textwidth]{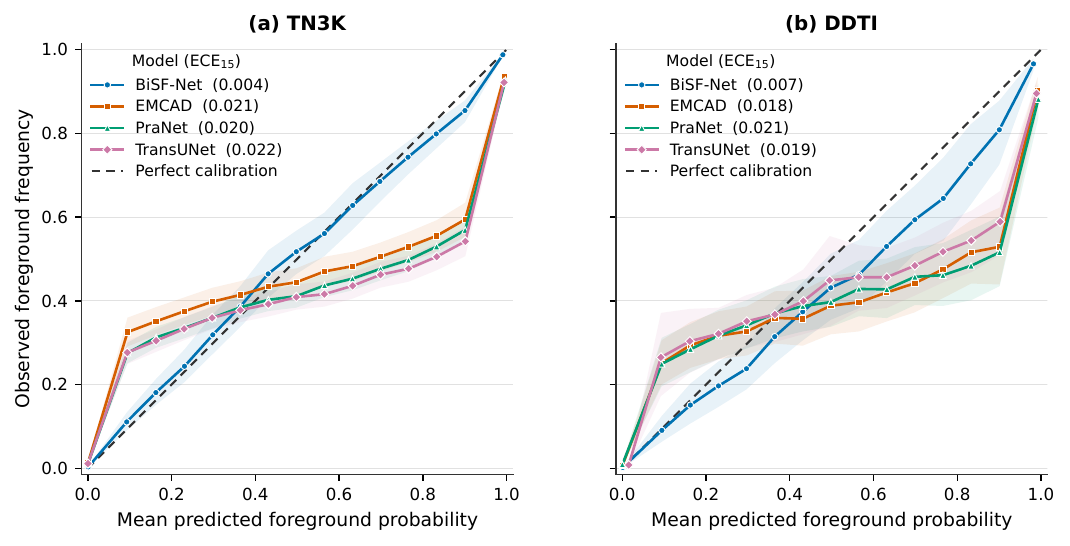}
\caption{Reliability diagrams for BiSF-Net and representative high-performing
comparators. Points aggregate fixed equal-width foreground-probability bins;
the diagonal denotes ideal calibration, and shaded bands are whole-image
confidence intervals. Legend values are global expected calibration error
computed from pooled reliability counts. The left panel reports TN3K and the
right panel reports DDTI.}
\label{sup:fig:reliability}
\end{figure}

\subsection{Transfer and degradation behavior}

In TN3K-to-DDTI transfer, BiSF-Net leads the compact comparison in zero-shot
DSC, HD95, and ASSD. Limited-label adaptation further improves overlap and
reduces both distance measures, demonstrating that target-domain adaptation
improves lesion coverage and contour placement together. Mamba-UNet provides
the nearest transfer results, while BiSF-Net retains the best values with
substantially fewer parameters.

Under the evaluated synthetic degradations, BiSF-Net records the highest
absolute DSC for speckle and blur and remains close to the best result under
contrast reduction. The examples in the main text show substantial mask
overlap and lesion-centered activation after degradation. These observations
are consistent with the use of degradation augmentation together with the
cross-scale refinement pathway.

\subsection{Qualitative contours and activation maps}

The TN3K contour examples include small or multifocal appearances, weak
lesion--tissue contrast, and speckled images. The DDTI examples add blurred and
weak-margin appearances. Across the displayed cases, the principal differences
among models are missed small regions, leakage into adjacent hypoechoic tissue,
and discontinuity along weak margins. BiSF-Net preserves small lesion regions
and follows the supplied contour with greater continuity in the shown examples.

Grad-CAM visualizations~\citep{selvaraju2017gradcam} provide a complementary
view of spatial evidence. Warm colors denote locations with larger attribution
at the selected target layer. BiSF-Net produces concentrated activation within
the annotated lesion, whereas several comparison maps extend into surrounding
tissue or form additional foci. The joint contour and activation views support
the interpretation that refined skip features and attention-guided MSR decoding
focus reconstruction on the relevant nodule region.
\end{document}